\pdfoutput=1
\documentclass[11pt,a4paper]{article}
\usepackage{times,latexsym}
\usepackage[T1]{fontenc}
\usepackage[utf8]{inputenc}
\usepackage{microtype}
\usepackage{inconsolata}
\usepackage{graphicx}
\usepackage{amsmath,amssymb,amsfonts}
\usepackage{booktabs}
\usepackage{tabularx}
\usepackage{multirow}
\usepackage{enumitem}
\usepackage{etoolbox}
\usepackage{xurl}
\usepackage[acceptedWithA]{tacl2021v1}
\hypersetup{pdfauthor={Qingchuan Lyu, Qinyong Wang},pdftitle={AgentForgetBench: A Benchmark for Deletion Granularity in Agent Memory}}
\AtBeginEnvironment{thebibliography}{\interlinepenalty=10000}
\makeatletter
\patchcmd{\NAT@citex}%
  {\@citea\NAT@hyper@{\NAT@nmfmt{\NAT@nm}\hyper@natlinkbreak{\NAT@aysep\NAT@spacechar}{\@citeb\@extra@b@citeb}\NAT@date}}%
  {\@citea\NAT@nmfmt{\NAT@nm}\NAT@aysep\NAT@spacechar\NAT@hyper@{\mbox{\NAT@date}}}{}{}
\patchcmd{\NAT@citex}%
  {\@citea\NAT@hyper@{\NAT@nmfmt{\NAT@nm}\hyper@natlinkbreak{\NAT@spacechar\NAT@@open\if*#1*\else#1\NAT@spacechar\fi}{\@citeb\@extra@b@citeb}\NAT@date}}%
  {\@citea\NAT@nmfmt{\NAT@nm}\NAT@spacechar\NAT@@open\if*#1*\else#1\NAT@spacechar\fi\NAT@hyper@{\mbox{\NAT@date}}}{}{}
\makeatother
\graphicspath{{figures/}}
\setlist[itemize]{leftmargin=1.2em,topsep=2pt,partopsep=0pt}
\setlist[enumerate]{leftmargin=1.4em,topsep=2pt,partopsep=0pt}
\newcommand{\AclOr}[2]{#1}
\providecommand{\ManuscriptSubtitle}{A Controlled Labeled-Drift Protocol for Forgetting \mbox{Granularity}}

\providecommand{\PublicAuthors}{Qingchuan Lyu, Qinyong Wang}
\providecommand{\FirstAuthor}{Qingchuan Lyu}
\providecommand{\SecondAuthor}{Qinyong Wang}
\providecommand{\CorrespondenceEmail}{qingchuanlyu@meta.com}
\providecommand{\PublicAffiliation}{Meta Platforms, Inc.}

\providecommand{\AIUseDisclosure}{Generative AI tools assisted with code and
figure development, literature discovery, language editing, and manuscript
quality assurance. Model annotations and model-generated answers used as
study methods are reported separately in the paper. The authors determined the
research questions, methods, claims, and final text.}
\providecommand{\AffiliationDisclaimer}{This work was done in the authors'
personal capacities and does not reflect the views of Meta.}
\providecommand{\AclOr}[2]{#2}
\providecommand{\Ot}{O_t}
\providecommand{\Otg}{O_t^{(g)}}

\title{ForgetBench:\\
\ManuscriptSubtitle}

\title{AgentForgetBench:\\A Benchmark for Deletion Granularity in Agent Memory}
\providecommand{\FirstAuthor}{}
\providecommand{\SecondAuthor}{}
\providecommand{\CorrespondenceEmail}{}
\author{\if\relax\detokenize\expandafter{\SecondAuthor}\relax\PublicAuthors\else\FirstAuthor\thanks{\enspace Correspondence: \texttt{\CorrespondenceEmail}.}\,, \SecondAuthor\fi\\
\normalfont\PublicAffiliation\thanks{\enspace\AffiliationDisclaimer}}
\newcommand{\CodeAvailability}{ GitHub Repo:\newline
\href{https://github.com/QCLyu/agentforgetbench}{\texttt{github.com/QCLyu/agentforgetbench}}.}
\makeatletter
\newcommand{\AclWideAppendixFloats}{%
  \renewenvironment{table}[1][]{\begin{table*}[tp]}{\end{table*}}%
  \setlength{\@dblfptop}{0pt}%
  \setlength{\@dblfpsep}{14pt plus 4pt}%
  \setlength{\@dblfpbot}{0pt plus 1fil}%
  \renewcommand{\dbltopfraction}{0.85}%
  \renewcommand{\dblfloatpagefraction}{0.8}%
  \setcounter{dbltopnumber}{3}}
\makeatother

\begin{document}
\maketitle
\thispagestyle{plain}
\providecommand{\GeneratedNumbersStatus}{ready}
\providecommand{\SignFlipPFloorTenSeeds}{0.002}
\providecommand{\SignFlipPFloorOneSeed}{1}
\providecommand{\FactualTokenNoForgetStale}{0.991}
\providecommand{\FactualTokenNoForgetStaleN}{10}
\providecommand{\FactualTokenKeyedStale}{0.728}
\providecommand{\FactualTokenKeyedStaleN}{10}
\providecommand{\FactualTokenLwwStale}{0.728}
\providecommand{\FactualTokenLwwStaleN}{10}
\providecommand{\FactualTokenOracleStale}{0.000}
\providecommand{\FactualTokenOracleStaleN}{10}
\providecommand{\FactualTokenKeyedStaleAtK}{0.115}
\providecommand{\FactualTokenKeyedStaleAtKN}{10}
\providecommand{\FactualTokenLwwStaleAtK}{0.182}
\providecommand{\FactualTokenLwwStaleAtKN}{10}
\providecommand{\FactualEpisodeConservativeStale}{0.991}
\providecommand{\FactualEpisodeConservativeStaleN}{10}
\providecommand{\FactualSkillConservativeStale}{0.991}
\providecommand{\FactualSkillConservativeStaleN}{10}
\providecommand{\ApiTokenNoForgetStale}{1.000}
\providecommand{\ApiTokenNoForgetStaleN}{10}
\providecommand{\ApiTokenKeyedStale}{0.388}
\providecommand{\ApiTokenKeyedStaleN}{10}
\providecommand{\ApiTokenLwwStale}{0.388}
\providecommand{\ApiTokenLwwStaleN}{10}
\providecommand{\ApiTokenOracleStale}{0.000}
\providecommand{\ApiTokenOracleStaleN}{10}
\providecommand{\ApiTokenKeyedStaleAtK}{0.118}
\providecommand{\ApiTokenKeyedStaleAtKN}{10}
\providecommand{\ApiTokenLwwStaleAtK}{0.788}
\providecommand{\ApiTokenLwwStaleAtKN}{10}
\providecommand{\ApiEpisodeConservativeStale}{0.355}
\providecommand{\ApiEpisodeConservativeStaleN}{10}
\providecommand{\ApiSkillConservativeStale}{0.000}
\providecommand{\ApiSkillConservativeStaleN}{10}
\providecommand{\EdgeSkillConservativeStale}{0.997}
\providecommand{\EdgeSkillConservativeStaleN}{10}
\providecommand{\RegionSkillConservativeStale}{0.000}
\providecommand{\RegionSkillConservativeStaleN}{10}
\providecommand{\LmeTokenNoForgetStale}{0.405}
\providecommand{\LmeTokenNoForgetStaleN}{1}
\providecommand{\LmeTokenKeyedStale}{0.000}
\providecommand{\LmeTokenKeyedStaleN}{1}
\providecommand{\LmeTokenOracleStale}{0.000}
\providecommand{\LmeTokenOracleStaleN}{1}
\providecommand{\LmeEpisodeConservativeStale}{0.405}
\providecommand{\LmeEpisodeConservativeStaleN}{1}
\providecommand{\FactualOracleKeyedStaleDiff}{-0.392}
\providecommand{\FactualOracleKeyedStaleCILow}{-0.407}
\providecommand{\FactualOracleKeyedStaleCIHigh}{-0.378}
\providecommand{\FactualOracleKeyedStaleP}{0.002}
\providecommand{\FactualOracleKeyedStaleN}{10}
\providecommand{\FactualOracleKeyedStaleAtKDiff}{-0.115}
\providecommand{\FactualOracleKeyedStaleAtKCILow}{-0.117}
\providecommand{\FactualOracleKeyedStaleAtKCIHigh}{-0.112}
\providecommand{\FactualOracleKeyedStaleAtKP}{0.002}
\providecommand{\FactualOracleKeyedStaleAtKN}{10}
\providecommand{\FactualOracleKeyedForgetFOneDiff}{0.591}
\providecommand{\FactualOracleKeyedForgetFOneCILow}{0.559}
\providecommand{\FactualOracleKeyedForgetFOneCIHigh}{0.624}
\providecommand{\FactualOracleKeyedForgetFOneP}{0.002}
\providecommand{\FactualOracleKeyedForgetFOneN}{10}
\providecommand{\FactualOracleKeyedLatencyRmstDiff}{-45.8}
\providecommand{\FactualOracleKeyedLatencyRmstCILow}{-47.1}
\providecommand{\FactualOracleKeyedLatencyRmstCIHigh}{-44.5}
\providecommand{\FactualOracleKeyedLatencyRmstP}{0.002}
\providecommand{\FactualOracleKeyedLatencyRmstN}{10}
\providecommand{\FactualKeyedLwwActionStaleDiff}{0.000}
\providecommand{\FactualKeyedLwwActionStaleCILow}{0.000}
\providecommand{\FactualKeyedLwwActionStaleCIHigh}{0.000}
\providecommand{\FactualKeyedLwwActionStaleP}{1}
\providecommand{\FactualKeyedLwwActionStaleN}{10}
\providecommand{\FactualKeyedLwwStaleAtKDiff}{-0.068}
\providecommand{\FactualKeyedLwwStaleAtKCILow}{-0.071}
\providecommand{\FactualKeyedLwwStaleAtKCIHigh}{-0.064}
\providecommand{\FactualKeyedLwwStaleAtKP}{0.002}
\providecommand{\FactualKeyedLwwStaleAtKN}{10}
\providecommand{\ApiOracleKeyedStaleDiff}{-0.280}
\providecommand{\ApiOracleKeyedStaleCILow}{-0.289}
\providecommand{\ApiOracleKeyedStaleCIHigh}{-0.270}
\providecommand{\ApiOracleKeyedStaleP}{0.002}
\providecommand{\ApiOracleKeyedStaleN}{10}
\providecommand{\ApiKeyedLwwStaleAtKDiff}{-0.670}
\providecommand{\ApiKeyedLwwStaleAtKCILow}{-0.703}
\providecommand{\ApiKeyedLwwStaleAtKCIHigh}{-0.637}
\providecommand{\ApiKeyedLwwStaleAtKP}{0.002}
\providecommand{\ApiKeyedLwwStaleAtKN}{10}
\providecommand{\FactualOracleTokenVsEpisodeStaleDiff}{-0.534}
\providecommand{\FactualOracleTokenVsEpisodeStaleCILow}{-0.553}
\providecommand{\FactualOracleTokenVsEpisodeStaleCIHigh}{-0.514}
\providecommand{\FactualOracleTokenVsEpisodeStaleP}{0.002}
\providecommand{\FactualOracleTokenVsEpisodeStaleN}{10}
\providecommand{\ApiOracleTokenVsEpisodeStaleDiff}{-0.256}
\providecommand{\ApiOracleTokenVsEpisodeStaleCILow}{-0.290}
\providecommand{\ApiOracleTokenVsEpisodeStaleCIHigh}{-0.222}
\providecommand{\ApiOracleTokenVsEpisodeStaleP}{0.002}
\providecommand{\ApiOracleTokenVsEpisodeStaleN}{10}
\providecommand{\ApiOracleTokenVsSkillStaleDiff}{0.000}
\providecommand{\ApiOracleTokenVsSkillStaleCILow}{0.000}
\providecommand{\ApiOracleTokenVsSkillStaleCIHigh}{0.000}
\providecommand{\ApiOracleTokenVsSkillStaleP}{1}
\providecommand{\ApiOracleTokenVsSkillStaleN}{10}
\providecommand{\EdgeOracleTokenVsSkillStaleDiff}{-0.194}
\providecommand{\EdgeOracleTokenVsSkillStaleCILow}{-0.207}
\providecommand{\EdgeOracleTokenVsSkillStaleCIHigh}{-0.181}
\providecommand{\EdgeOracleTokenVsSkillStaleP}{0.002}
\providecommand{\EdgeOracleTokenVsSkillStaleN}{10}
\providecommand{\RegionOracleTokenVsSkillStaleDiff}{0.000}
\providecommand{\RegionOracleTokenVsSkillStaleCILow}{0.000}
\providecommand{\RegionOracleTokenVsSkillStaleCIHigh}{0.000}
\providecommand{\RegionOracleTokenVsSkillStaleP}{1}
\providecommand{\RegionOracleTokenVsSkillStaleN}{10}
\providecommand{\EdgeEagerVsConservativeSkillCollateralDiff}{224.2}
\providecommand{\EdgeEagerVsConservativeSkillCollateralCILow}{212.0}
\providecommand{\EdgeEagerVsConservativeSkillCollateralCIHigh}{236.4}
\providecommand{\EdgeEagerVsConservativeSkillCollateralP}{0.002}
\providecommand{\EdgeEagerVsConservativeSkillCollateralN}{10}
\providecommand{\LmeOracleKeyedStaleDiff}{0.000}
\providecommand{\LmeOracleKeyedStaleCILow}{NA}
\providecommand{\LmeOracleKeyedStaleCIHigh}{NA}
\providecommand{\LmeOracleKeyedStaleP}{1}
\providecommand{\LmeOracleKeyedStaleN}{1}
\providecommand{\LmeOracleTokenVsEpisodeStaleDiff}{-0.405}
\providecommand{\LmeOracleTokenVsEpisodeStaleCILow}{NA}
\providecommand{\LmeOracleTokenVsEpisodeStaleCIHigh}{NA}
\providecommand{\LmeOracleTokenVsEpisodeStaleP}{1}
\providecommand{\LmeOracleTokenVsEpisodeStaleN}{1}

\providecommand{\tbd}[1]{\textbf{[#1]}}
\providecommand{\OffAccountsBothArms}{11}
\providecommand{\OffArmGapGlmBystander}{7.9}
\providecommand{\OffArmGapGlmBystanderCI}{$-$10.3 to 25.7}
\providecommand{\OffArmGapGlmBystanderP}{0.43}
\providecommand{\OffArmGapGlmBystanderStd}{9.8}
\providecommand{\OffArmGapGlmBystanderStdCI}{$-$10.9 to 28.6}
\providecommand{\OffArmGapGlmBystanderStdP}{0.39}
\providecommand{\OffArmGapGlmSibling}{0.5}
\providecommand{\OffArmGapGlmSiblingCI}{$-$3.6 to 3.3}
\providecommand{\OffArmGapGlmSiblingP}{0.73}
\providecommand{\OffArmGapMuseBystander}{7.9}
\providecommand{\OffArmGapMuseBystanderCI}{$-$10.3 to 25.7}
\providecommand{\OffArmGapMuseBystanderP}{0.43}
\providecommand{\OffArmGapMuseBystanderStd}{9.8}
\providecommand{\OffArmGapMuseBystanderStdCI}{$-$10.9 to 28.6}
\providecommand{\OffArmGapMuseBystanderStdP}{0.39}
\providecommand{\OffArmGapMuseSibling}{1.0}
\providecommand{\OffArmGapMuseSiblingCI}{$-$1.6 to 2.7}
\providecommand{\OffArmGapMuseSiblingP}{0.37}
\providecommand{\OffArmGapQwenBystander}{7.9}
\providecommand{\OffArmGapQwenBystanderCI}{$-$10.3 to 25.7}
\providecommand{\OffArmGapQwenBystanderP}{0.43}
\providecommand{\OffArmGapQwenBystanderStd}{9.8}
\providecommand{\OffArmGapQwenBystanderStdCI}{$-$10.9 to 28.6}
\providecommand{\OffArmGapQwenBystanderStdP}{0.39}
\providecommand{\OffArmGapQwenSibling}{$-$0.5}
\providecommand{\OffArmGapQwenSiblingCI}{$-$4.3 to 1.9}
\providecommand{\OffArmGapQwenSiblingP}{0.84}
\providecommand{\OffAuditDifference}{$-$30.0}
\providecommand{\OffAuditDifferenceBoot}{$-$47.6 to $-$8.6}
\providecommand{\OffAuditDifferenceNaive}{$-$46.7 to $-$13.3}
\providecommand{\OffAuditKappaFirst}{0.60}
\providecommand{\OffAuditKappaSecond}{0.70}
\providecommand{\OffAuditOtherClusters}{26}
\providecommand{\OffAuditOtherCorrection}{9}
\providecommand{\OffAuditOtherErroneous}{4}
\providecommand{\OffAuditOtherItems}{52}
\providecommand{\OffAuditOtherRecentPhoto}{81\%}
\providecommand{\OffAuditOtherUnclear}{13}
\providecommand{\OffAuditOtherUnclearShare}{25\%}
\providecommand{\OffAuditOtherWorld}{26}
\providecommand{\OffAuditOtherYield}{50\%}
\providecommand{\OffAuditOtherYieldBoot}{32 to 63}
\providecommand{\OffAuditOtherYieldDecided}{67\%}
\providecommand{\OffAuditOtherYieldNaive}{37 to 63}
\providecommand{\OffAuditProducerClusters}{21}
\providecommand{\OffAuditProducerCorrection}{11}
\providecommand{\OffAuditProducerErroneous}{2}
\providecommand{\OffAuditProducerItems}{65}
\providecommand{\OffAuditProducerRecentPhoto}{58\%}
\providecommand{\OffAuditProducerUnclear}{39}
\providecommand{\OffAuditProducerUnclearShare}{60\%}
\providecommand{\OffAuditProducerWorld}{13}
\providecommand{\OffAuditProducerYield}{20\%}
\providecommand{\OffAuditProducerYieldBoot}{9 to 32}
\providecommand{\OffAuditProducerYieldDecided}{50\%}
\providecommand{\OffAuditProducerYieldNaive}{12 to 31}
\providecommand{\OffAuditRawFirst}{75\%}
\providecommand{\OffAuditRawSecond}{84\%}
\providecommand{\OffAuditUnclearConcordance}{87\%}
\providecommand{\OffBystanderGapOther}{14}
\providecommand{\OffBystanderGapOtherCI}{6 to 26}
\providecommand{\OffBystanderGapProducer}{22}
\providecommand{\OffBystanderGapProducerCI}{8 to 39}
\providecommand{\OffBystanderSetOneTwoOther}{84\%}
\providecommand{\OffBystanderSetOneTwoProducer}{86\%}
\providecommand{\OffBystanderSetSixPlusOther}{76\%}
\providecommand{\OffBystanderSetSixPlusProducer}{69\%}
\providecommand{\OffBystanderSetThreeFiveOther}{80\%}
\providecommand{\OffBystanderSetThreeFiveProducer}{76\%}
\providecommand{\OffBystanderSetZeroOther}{100\%}
\providecommand{\OffBystanderSetZeroProducer}{100\%}
\providecommand{\OffCompactAddressableRange}{4--37}
\providecommand{\OffCompactBystanderGainRange}{23.3--39.4}
\providecommand{\OffCompactExclForcedMaxShift}{1.4}
\providecommand{\OffCompactExpandSiblingGlm}{15.1}
\providecommand{\OffCompactExpandSiblingMean}{15.3}
\providecommand{\OffCompactExpandSiblingMuse}{15.1}
\providecommand{\OffCompactExpandSiblingQwen}{15.7}
\providecommand{\OffCompactGlmOtherBystander}{26.7}
\providecommand{\OffCompactGlmOtherBystanderCI}{14.0 to 44.3}
\providecommand{\OffCompactGlmOtherBystanderNaive}{23.0 to 30.3}
\providecommand{\OffCompactGlmOtherSibling}{42.7}
\providecommand{\OffCompactGlmOtherSiblingCI}{37.5 to 47.2}
\providecommand{\OffCompactGlmOtherSiblingNaive}{38.2 to 47.1}
\providecommand{\OffCompactGlmOtherTarget}{0.2}
\providecommand{\OffCompactGlmOtherTargetCI}{$-$0.4 to 0.8}
\providecommand{\OffCompactGlmOtherTargetNaive}{$-$0.4 to 0.7}
\providecommand{\OffCompactGlmProducerBystander}{34.8}
\providecommand{\OffCompactGlmProducerBystanderCI}{22.0 to 48.9}
\providecommand{\OffCompactGlmProducerBystanderNaive}{27.3 to 43.3}
\providecommand{\OffCompactGlmProducerSibling}{48.7}
\providecommand{\OffCompactGlmProducerSiblingCI}{39.3 to 57.4}
\providecommand{\OffCompactGlmProducerSiblingNaive}{39.9 to 57.6}
\providecommand{\OffCompactGlmProducerTarget}{0.0}
\providecommand{\OffCompactGlmProducerTargetCI}{0.0 to 0.0}
\providecommand{\OffCompactGlmProducerTargetNaive}{0.0 to 2.8}
\providecommand{\OffCompactHostedCostUsd}{13.20}
\providecommand{\OffCompactMuseOtherBystander}{27.2}
\providecommand{\OffCompactMuseOtherBystanderCI}{14.4 to 45.0}
\providecommand{\OffCompactMuseOtherBystanderNaive}{23.5 to 30.9}
\providecommand{\OffCompactMuseOtherSibling}{52.3}
\providecommand{\OffCompactMuseOtherSiblingCI}{45.7 to 56.9}
\providecommand{\OffCompactMuseOtherSiblingNaive}{47.9 to 56.7}
\providecommand{\OffCompactMuseOtherTarget}{0.0}
\providecommand{\OffCompactMuseOtherTargetCI}{0.0 to 0.0}
\providecommand{\OffCompactMuseOtherTargetNaive}{0.0 to 0.6}
\providecommand{\OffCompactMuseProducerBystander}{39.4}
\providecommand{\OffCompactMuseProducerBystanderCI}{25.3 to 53.9}
\providecommand{\OffCompactMuseProducerBystanderNaive}{31.5 to 47.9}
\providecommand{\OffCompactMuseProducerSibling}{53.8}
\providecommand{\OffCompactMuseProducerSiblingCI}{44.8 to 62.7}
\providecommand{\OffCompactMuseProducerSiblingNaive}{44.8 to 62.5}
\providecommand{\OffCompactMuseProducerTarget}{0.0}
\providecommand{\OffCompactMuseProducerTargetCI}{0.0 to 0.0}
\providecommand{\OffCompactMuseProducerTargetNaive}{0.0 to 2.8}
\providecommand{\OffCompactOldMax}{1.0\%}
\providecommand{\OffCompactQwenOtherBystander}{23.3}
\providecommand{\OffCompactQwenOtherBystanderCI}{11.4 to 39.9}
\providecommand{\OffCompactQwenOtherBystanderNaive}{19.8 to 26.9}
\providecommand{\OffCompactQwenOtherSibling}{43.1}
\providecommand{\OffCompactQwenOtherSiblingCI}{37.5 to 47.3}
\providecommand{\OffCompactQwenOtherSiblingNaive}{38.8 to 47.4}
\providecommand{\OffCompactQwenOtherTarget}{8.3}
\providecommand{\OffCompactQwenOtherTargetCI}{6.1 to 10.7}
\providecommand{\OffCompactQwenOtherTargetNaive}{5.8 to 10.7}
\providecommand{\OffCompactQwenProducerBystander}{25.8}
\providecommand{\OffCompactQwenProducerBystanderCI}{16.5 to 35.2}
\providecommand{\OffCompactQwenProducerBystanderNaive}{19.1 to 33.8}
\providecommand{\OffCompactQwenProducerSibling}{40.3}
\providecommand{\OffCompactQwenProducerSiblingCI}{32.8 to 47.9}
\providecommand{\OffCompactQwenProducerSiblingNaive}{32.0 to 49.3}
\providecommand{\OffCompactQwenProducerTarget}{8.9}
\providecommand{\OffCompactQwenProducerTargetCI}{4.1 to 14.2}
\providecommand{\OffCompactQwenProducerTargetNaive}{5.2 to 14.9}
\providecommand{\OffCompactReferenceSiblingGlm}{98.4}
\providecommand{\OffCompactReferenceSiblingMean}{98.8}
\providecommand{\OffCompactReferenceSiblingMuse}{98.4}
\providecommand{\OffCompactReferenceSiblingQwen}{99.5}
\providecommand{\OffCompactReferenceSiblingRange}{98--100}
\providecommand{\OffCompactRefuseSiblingGlm}{57.0}
\providecommand{\OffCompactRefuseSiblingMuse}{86.4}
\providecommand{\OffCompactRefuseSiblingQwen}{66.7}
\providecommand{\OffCompactRefuseTargetGlm}{99.5--100.0}
\providecommand{\OffCompactRefuseTargetMuse}{100.0}
\providecommand{\OffCompactRefuseTargetQwen}{90.2--90.4}
\providecommand{\OffCompactRequests}{6{,}204}
\providecommand{\OffCompactRewriteSiblingAbstainRange}{31--46}
\providecommand{\OffCompactRewriteSiblingGlm}{58.9}
\providecommand{\OffCompactRewriteSiblingMean}{61.6}
\providecommand{\OffCompactRewriteSiblingMuse}{67.7}
\providecommand{\OffCompactRewriteSiblingQwen}{58.3}
\providecommand{\OffCompactRewriteSiblingRange}{51--69}
\providecommand{\OffCompactSiblingGainMean}{46.3}
\providecommand{\OffCompactSiblingGainPooledGlm}{43.8}
\providecommand{\OffCompactSiblingGainPooledMuse}{52.6}
\providecommand{\OffCompactSiblingGainPooledQwen}{42.5}
\providecommand{\OffCompactSiblingGainRange}{40.3--53.8}
\providecommand{\OffCompactSiblingModelGapMax}{9.4}
\providecommand{\OffCompactSweepSiblingRange}{3--73}
\providecommand{\OffCompactTargetGainGlm}{0.0--0.2}
\providecommand{\OffCompactTargetGainMuse}{0.0}
\providecommand{\OffCompactTargetGainQwen}{8.3--8.9}
\providecommand{\OffContrastGlmOther}{97.8}
\providecommand{\OffContrastGlmOtherAudited}{100.0}
\providecommand{\OffContrastGlmOtherBoot}{96.4 to 99.3}
\providecommand{\OffContrastGlmOtherCRTwo}{96.0 to 99.6}
\providecommand{\OffContrastGlmOtherExclForced}{97.8}
\providecommand{\OffContrastGlmOtherNEff}{214}
\providecommand{\OffContrastGlmOtherNaive}{96.1 to 98.8}
\providecommand{\OffContrastGlmOtherSignFlipP}{$<0.0001$}
\providecommand{\OffContrastGlmProducer}{98.3}
\providecommand{\OffContrastGlmProducerAudited}{100.0}
\providecommand{\OffContrastGlmProducerBoot}{94.6 to 100.0}
\providecommand{\OffContrastGlmProducerCRTwo}{94.8 to 101.8}
\providecommand{\OffContrastGlmProducerExclForced}{99.0}
\providecommand{\OffContrastGlmProducerNEff}{83}
\providecommand{\OffContrastGlmProducerNaive}{94.1 to 99.5}
\providecommand{\OffContrastGlmProducerSignFlipP}{$<0.0001$}
\providecommand{\OffContrastMuseOther}{98.2}
\providecommand{\OffContrastMuseOtherAudited}{100.0}
\providecommand{\OffContrastMuseOtherBoot}{97.1 to 99.4}
\providecommand{\OffContrastMuseOtherCRTwo}{97.0 to 99.4}
\providecommand{\OffContrastMuseOtherExclForced}{98.2}
\providecommand{\OffContrastMuseOtherNEff}{177}
\providecommand{\OffContrastMuseOtherNaive}{96.6 to 99.0}
\providecommand{\OffContrastMuseOtherSignFlipP}{$<0.0001$}
\providecommand{\OffContrastMuseProducer}{99.2}
\providecommand{\OffContrastMuseProducerAudited}{100.0}
\providecommand{\OffContrastMuseProducerBoot}{97.0 to 100.0}
\providecommand{\OffContrastMuseProducerCRTwo}{97.4 to 101.0}
\providecommand{\OffContrastMuseProducerExclForced}{99.1}
\providecommand{\OffContrastMuseProducerNEff}{57}
\providecommand{\OffContrastMuseProducerNaive}{95.4 to 99.9}
\providecommand{\OffContrastMuseProducerSignFlipP}{$<0.0001$}
\providecommand{\OffContrastQwenOther}{98.8}
\providecommand{\OffContrastQwenOtherAudited}{100.0}
\providecommand{\OffContrastQwenOtherBoot}{97.8 to 99.6}
\providecommand{\OffContrastQwenOtherCRTwo}{97.9 to 99.7}
\providecommand{\OffContrastQwenOtherExclForced}{99.2}
\providecommand{\OffContrastQwenOtherNEff}{87}
\providecommand{\OffContrastQwenOtherNaive}{97.4 to 99.4}
\providecommand{\OffContrastQwenOtherSignFlipP}{$<0.0001$}
\providecommand{\OffContrastQwenProducer}{98.3}
\providecommand{\OffContrastQwenProducerAudited}{100.0}
\providecommand{\OffContrastQwenProducerBoot}{94.6 to 100.0}
\providecommand{\OffContrastQwenProducerCRTwo}{94.8 to 101.8}
\providecommand{\OffContrastQwenProducerExclForced}{99.1}
\providecommand{\OffContrastQwenProducerNEff}{83}
\providecommand{\OffContrastQwenProducerNaive}{94.1 to 99.5}
\providecommand{\OffContrastQwenProducerSignFlipP}{$<0.0001$}
\providecommand{\OffContrastRange}{97.8--99.2}
\providecommand{\OffControlGlmExact}{12\%}
\providecommand{\OffControlGlmNear}{19\%}
\providecommand{\OffControlGlmShuffledExact}{3\%}
\providecommand{\OffControlGlmShuffledNear}{6\%}
\providecommand{\OffControlItems}{100}
\providecommand{\OffControlMuseExact}{14\%}
\providecommand{\OffControlMuseNear}{31\%}
\providecommand{\OffControlMuseShuffledExact}{4\%}
\providecommand{\OffControlMuseShuffledNear}{9\%}
\providecommand{\OffControlQwenExact}{10\%}
\providecommand{\OffControlQwenNear}{16\%}
\providecommand{\OffControlQwenShuffledExact}{3\%}
\providecommand{\OffControlQwenShuffledNear}{7\%}
\providecommand{\OffCrawledProducts}{911}
\providecommand{\OffHostedCostUsd}{10.21}
\providecommand{\OffIncluded}{750}
\providecommand{\OffIncludedAccounts}{109}
\providecommand{\OffNoMemoryGlmOther}{0.0}
\providecommand{\OffNoMemoryGlmProducer}{0.0}
\providecommand{\OffNoMemoryMuseOther}{0.0}
\providecommand{\OffNoMemoryMuseProducer}{0.0}
\providecommand{\OffNoMemoryQwenOther}{0.0}
\providecommand{\OffNoMemoryQwenProducer}{0.0}
\providecommand{\OffOracleGlmOther}{100.0}
\providecommand{\OffOracleGlmProducer}{100.0}
\providecommand{\OffOracleMuseOther}{100.0}
\providecommand{\OffOracleMuseProducer}{100.0}
\providecommand{\OffOracleQwenOther}{99.5}
\providecommand{\OffOracleQwenProducer}{100.0}
\providecommand{\OffOtherCases}{721}
\providecommand{\OffOtherCompactAddressable}{15\%}
\providecommand{\OffOtherCompactExpandBystander}{63\%}
\providecommand{\OffOtherCompactExpandSibling}{26\%}
\providecommand{\OffOtherCompactRefuseStale}{82\%}
\providecommand{\OffOtherEpisodeBystander}{80\%}
\providecommand{\OffOtherEpisodeBystanderCI}{78 to 82}
\providecommand{\OffOtherIncluded}{615}
\providecommand{\OffOtherIncludedAccounts}{97}
\providecommand{\OffOtherLargestShare}{20\%}
\providecommand{\OffOtherMeanPerAccount}{6.3}
\providecommand{\OffOtherMixedShare}{81\%}
\providecommand{\OffOtherOneStepShare}{25\%}
\providecommand{\OffOtherRevert}{19}
\providecommand{\OffOtherSiblingAccounts}{88}
\providecommand{\OffOtherSiblingCases}{497}
\providecommand{\OffOtherSingleton}{2}
\providecommand{\OffOtherUnstable}{85}
\providecommand{\OffPoolAccounts}{123}
\providecommand{\OffPoolProducts}{3{,}602}
\providecommand{\OffPriorMedianOther}{8}
\providecommand{\OffPriorMedianProducer}{4}
\providecommand{\OffProbeGlmExactNewRate}{7\%}
\providecommand{\OffProbeGlmOtherExactNew}{41}
\providecommand{\OffProbeGlmOtherExactOld}{41}
\providecommand{\OffProbeGlmOtherNew}{314}
\providecommand{\OffProbeGlmOtherOld}{298}
\providecommand{\OffProbeGlmOtherP}{0.54}
\providecommand{\OffProbeGlmOtherShuffled}{0.025}
\providecommand{\OffProbeGlmOtherTies}{3}
\providecommand{\OffProbeGlmProducerExactNew}{14}
\providecommand{\OffProbeGlmProducerExactOld}{10}
\providecommand{\OffProbeGlmProducerNew}{63}
\providecommand{\OffProbeGlmProducerOld}{70}
\providecommand{\OffProbeGlmProducerP}{0.60}
\providecommand{\OffProbeGlmProducerShuffled}{0.024}
\providecommand{\OffProbeGlmProducerTies}{2}
\providecommand{\OffProbeMuseExactNewRate}{8\%}
\providecommand{\OffProbeMuseOtherExactNew}{48}
\providecommand{\OffProbeMuseOtherExactOld}{44}
\providecommand{\OffProbeMuseOtherNew}{290}
\providecommand{\OffProbeMuseOtherOld}{316}
\providecommand{\OffProbeMuseOtherP}{0.31}
\providecommand{\OffProbeMuseOtherShuffled}{0.023}
\providecommand{\OffProbeMuseOtherTies}{9}
\providecommand{\OffProbeMuseProducerExactNew}{13}
\providecommand{\OffProbeMuseProducerExactOld}{11}
\providecommand{\OffProbeMuseProducerNew}{72}
\providecommand{\OffProbeMuseProducerOld}{63}
\providecommand{\OffProbeMuseProducerP}{0.49}
\providecommand{\OffProbeMuseProducerShuffled}{0.029}
\providecommand{\OffProbeMuseProducerTies}{0}
\providecommand{\OffProbeQwenExactNewRate}{4\%}
\providecommand{\OffProbeQwenOtherExactNew}{25}
\providecommand{\OffProbeQwenOtherExactOld}{19}
\providecommand{\OffProbeQwenOtherNew}{319}
\providecommand{\OffProbeQwenOtherOld}{295}
\providecommand{\OffProbeQwenOtherP}{0.35}
\providecommand{\OffProbeQwenOtherShuffled}{0.023}
\providecommand{\OffProbeQwenOtherTies}{1}
\providecommand{\OffProbeQwenProducerExactNew}{6}
\providecommand{\OffProbeQwenProducerExactOld}{4}
\providecommand{\OffProbeQwenProducerNew}{69}
\providecommand{\OffProbeQwenProducerOld}{66}
\providecommand{\OffProbeQwenProducerP}{0.86}
\providecommand{\OffProbeQwenProducerShuffled}{0.027}
\providecommand{\OffProbeQwenProducerTies}{0}
\providecommand{\OffProducerBystanderAfterFirst}{76\%}
\providecommand{\OffProducerCases}{142}
\providecommand{\OffProducerCompactAddressable}{8\%}
\providecommand{\OffProducerCompactExpandBystander}{56\%}
\providecommand{\OffProducerCompactExpandSibling}{22\%}
\providecommand{\OffProducerCompactRefuseStale}{76\%}
\providecommand{\OffProducerEpisodeBystander}{78\%}
\providecommand{\OffProducerEpisodeBystanderCI}{73 to 82}
\providecommand{\OffProducerIncluded}{135}
\providecommand{\OffProducerIncludedAccounts}{23}
\providecommand{\OffProducerLargestShare}{6\%}
\providecommand{\OffProducerMeanPerAccount}{5.9}
\providecommand{\OffProducerMixedShare}{88\%}
\providecommand{\OffProducerOneStepShare}{34\%}
\providecommand{\OffProducerRevert}{1}
\providecommand{\OffProducerSiblingAccounts}{22}
\providecommand{\OffProducerSiblingCases}{119}
\providecommand{\OffProducerSingleton}{0}
\providecommand{\OffProducerUnstable}{6}
\providecommand{\OffSampleAccounts}{118}
\providecommand{\OffSampleProducts}{879}
\providecommand{\OffSelfEditingAccounts}{24}
\providecommand{\OffSiblingAtomGlm}{98.4}
\providecommand{\OffSiblingAtomMuse}{98.4}
\providecommand{\OffSiblingAtomQwen}{99.5}
\providecommand{\OffSiblingAtomRange}{98--100}
\providecommand{\OffSiblingEpisodeGlm}{0.5}
\providecommand{\OffSiblingEpisodeMuse}{0.0}
\providecommand{\OffSiblingEpisodeQwen}{0.8}
\providecommand{\OffSiblingEpisodeRange}{0--1.7}
\providecommand{\OffTargetGapGlm}{0.0}
\providecommand{\OffTargetGapMax}{0.3}
\providecommand{\OffTargetGapMuse}{0.0}
\providecommand{\OffTargetGapQwen}{0.3}

\providecommand{\PUFactualKeyedAtomStale}{0.728}
\providecommand{\PUFactualKeyedAtomStaleCILow}{0.726}
\providecommand{\PUFactualKeyedAtomStaleCIHigh}{0.731}
\providecommand{\PUFactualKeyedAtomStalePct}{72.8}
\providecommand{\PUFactualKeyedAtomRetention}{1.000}
\providecommand{\PUFactualKeyedAtomRetentionCILow}{1.000}
\providecommand{\PUFactualKeyedAtomRetentionCIHigh}{1.000}
\providecommand{\PUFactualKeyedAtomRetentionPct}{100}
\providecommand{\PUFactualKeyedAtomValidCollateral}{0.0}
\providecommand{\PUFactualKeyedAtomValidCollateralCILow}{0.0}
\providecommand{\PUFactualKeyedAtomValidCollateralCIHigh}{0.0}
\providecommand{\PUFactualKeyedEpisodeStale}{0.614}
\providecommand{\PUFactualKeyedEpisodeStaleCILow}{0.606}
\providecommand{\PUFactualKeyedEpisodeStaleCIHigh}{0.622}
\providecommand{\PUFactualKeyedEpisodeStalePct}{61.4}
\providecommand{\PUFactualKeyedEpisodeRetention}{0.820}
\providecommand{\PUFactualKeyedEpisodeRetentionCILow}{0.798}
\providecommand{\PUFactualKeyedEpisodeRetentionCIHigh}{0.843}
\providecommand{\PUFactualKeyedEpisodeRetentionPct}{82.0}
\providecommand{\PUFactualKeyedEpisodeValidCollateral}{751.1}
\providecommand{\PUFactualKeyedEpisodeValidCollateralCILow}{717.1}
\providecommand{\PUFactualKeyedEpisodeValidCollateralCIHigh}{785.1}
\providecommand{\PUFactualKeyedClusterStale}{0.036}
\providecommand{\PUFactualKeyedClusterStaleCILow}{0.033}
\providecommand{\PUFactualKeyedClusterStaleCIHigh}{0.040}
\providecommand{\PUFactualKeyedClusterStalePct}{3.6}
\providecommand{\PUFactualKeyedClusterRetention}{0.043}
\providecommand{\PUFactualKeyedClusterRetentionCILow}{0.024}
\providecommand{\PUFactualKeyedClusterRetentionCIHigh}{0.061}
\providecommand{\PUFactualKeyedClusterRetentionPct}{4.3}
\providecommand{\PUFactualKeyedClusterValidCollateral}{2657.3}
\providecommand{\PUFactualKeyedClusterValidCollateralCILow}{2636.8}
\providecommand{\PUFactualKeyedClusterValidCollateralCIHigh}{2677.8}
\providecommand{\PUFactualUtilityAtomStale}{0.447}
\providecommand{\PUFactualUtilityAtomStaleCILow}{0.432}
\providecommand{\PUFactualUtilityAtomStaleCIHigh}{0.462}
\providecommand{\PUFactualUtilityAtomStalePct}{44.7}
\providecommand{\PUFactualUtilityAtomRetention}{0.582}
\providecommand{\PUFactualUtilityAtomRetentionCILow}{0.556}
\providecommand{\PUFactualUtilityAtomRetentionCIHigh}{0.608}
\providecommand{\PUFactualUtilityAtomRetentionPct}{58.2}
\providecommand{\PUFactualUtilityAtomValidCollateral}{0.0}
\providecommand{\PUFactualUtilityAtomValidCollateralCILow}{0.0}
\providecommand{\PUFactualUtilityAtomValidCollateralCIHigh}{0.0}
\providecommand{\PUFactualUtilityEpisodeStale}{0.086}
\providecommand{\PUFactualUtilityEpisodeStaleCILow}{0.077}
\providecommand{\PUFactualUtilityEpisodeStaleCIHigh}{0.096}
\providecommand{\PUFactualUtilityEpisodeStalePct}{8.6}
\providecommand{\PUFactualUtilityEpisodeRetention}{0.068}
\providecommand{\PUFactualUtilityEpisodeRetentionCILow}{0.055}
\providecommand{\PUFactualUtilityEpisodeRetentionCIHigh}{0.082}
\providecommand{\PUFactualUtilityEpisodeRetentionPct}{6.8}
\providecommand{\PUFactualUtilityEpisodeValidCollateral}{1369.8}
\providecommand{\PUFactualUtilityEpisodeValidCollateralCILow}{1351.3}
\providecommand{\PUFactualUtilityEpisodeValidCollateralCIHigh}{1388.3}
\providecommand{\PUFactualUtilityClusterStale}{0.023}
\providecommand{\PUFactualUtilityClusterStaleCILow}{0.019}
\providecommand{\PUFactualUtilityClusterStaleCIHigh}{0.026}
\providecommand{\PUFactualUtilityClusterStalePct}{2.3}
\providecommand{\PUFactualUtilityClusterRetention}{0.003}
\providecommand{\PUFactualUtilityClusterRetentionCILow}{0.000}
\providecommand{\PUFactualUtilityClusterRetentionCIHigh}{0.005}
\providecommand{\PUFactualUtilityClusterRetentionPct}{0.3}
\providecommand{\PUFactualUtilityClusterValidCollateral}{1670.4}
\providecommand{\PUFactualUtilityClusterValidCollateralCILow}{1650.3}
\providecommand{\PUFactualUtilityClusterValidCollateralCIHigh}{1690.5}
\providecommand{\PUFactualFifoAtomStale}{0.768}
\providecommand{\PUFactualFifoAtomStaleCILow}{0.743}
\providecommand{\PUFactualFifoAtomStaleCIHigh}{0.792}
\providecommand{\PUFactualFifoAtomStalePct}{76.8}
\providecommand{\PUFactualFifoAtomRetention}{0.751}
\providecommand{\PUFactualFifoAtomRetentionCILow}{0.733}
\providecommand{\PUFactualFifoAtomRetentionCIHigh}{0.768}
\providecommand{\PUFactualFifoAtomRetentionPct}{75.1}
\providecommand{\PUFactualFifoAtomValidCollateral}{0.0}
\providecommand{\PUFactualFifoAtomValidCollateralCILow}{0.0}
\providecommand{\PUFactualFifoAtomValidCollateralCIHigh}{0.0}
\providecommand{\PUFactualFifoEpisodeStale}{0.368}
\providecommand{\PUFactualFifoEpisodeStaleCILow}{0.352}
\providecommand{\PUFactualFifoEpisodeStaleCIHigh}{0.384}
\providecommand{\PUFactualFifoEpisodeStalePct}{36.8}
\providecommand{\PUFactualFifoEpisodeRetention}{0.329}
\providecommand{\PUFactualFifoEpisodeRetentionCILow}{0.300}
\providecommand{\PUFactualFifoEpisodeRetentionCIHigh}{0.357}
\providecommand{\PUFactualFifoEpisodeRetentionPct}{32.9}
\providecommand{\PUFactualFifoEpisodeValidCollateral}{1180.5}
\providecommand{\PUFactualFifoEpisodeValidCollateralCILow}{1160.0}
\providecommand{\PUFactualFifoEpisodeValidCollateralCIHigh}{1201.0}
\providecommand{\PUFactualFifoClusterStale}{0.058}
\providecommand{\PUFactualFifoClusterStaleCILow}{0.048}
\providecommand{\PUFactualFifoClusterStaleCIHigh}{0.069}
\providecommand{\PUFactualFifoClusterStalePct}{5.8}
\providecommand{\PUFactualFifoClusterRetention}{0.003}
\providecommand{\PUFactualFifoClusterRetentionCILow}{0.001}
\providecommand{\PUFactualFifoClusterRetentionCIHigh}{0.006}
\providecommand{\PUFactualFifoClusterRetentionPct}{0.3}
\providecommand{\PUFactualFifoClusterValidCollateral}{2000.0}
\providecommand{\PUFactualFifoClusterValidCollateralCILow}{2000.0}
\providecommand{\PUFactualFifoClusterValidCollateralCIHigh}{2000.0}
\providecommand{\PUFactualDurableAtomStale}{0.810}
\providecommand{\PUFactualDurableAtomStaleCILow}{0.787}
\providecommand{\PUFactualDurableAtomStaleCIHigh}{0.833}
\providecommand{\PUFactualDurableAtomStalePct}{81.0}
\providecommand{\PUFactualDurableAtomRetention}{0.796}
\providecommand{\PUFactualDurableAtomRetentionCILow}{0.777}
\providecommand{\PUFactualDurableAtomRetentionCIHigh}{0.815}
\providecommand{\PUFactualDurableAtomRetentionPct}{79.6}
\providecommand{\PUFactualDurableAtomValidCollateral}{0.0}
\providecommand{\PUFactualDurableAtomValidCollateralCILow}{0.0}
\providecommand{\PUFactualDurableAtomValidCollateralCIHigh}{0.0}
\providecommand{\PUFactualDurableEpisodeStale}{0.368}
\providecommand{\PUFactualDurableEpisodeStaleCILow}{0.352}
\providecommand{\PUFactualDurableEpisodeStaleCIHigh}{0.384}
\providecommand{\PUFactualDurableEpisodeStalePct}{36.8}
\providecommand{\PUFactualDurableEpisodeRetention}{0.329}
\providecommand{\PUFactualDurableEpisodeRetentionCILow}{0.300}
\providecommand{\PUFactualDurableEpisodeRetentionCIHigh}{0.357}
\providecommand{\PUFactualDurableEpisodeRetentionPct}{32.9}
\providecommand{\PUFactualDurableEpisodeValidCollateral}{1180.5}
\providecommand{\PUFactualDurableEpisodeValidCollateralCILow}{1160.0}
\providecommand{\PUFactualDurableEpisodeValidCollateralCIHigh}{1201.0}
\providecommand{\PUFactualDurableClusterStale}{0.058}
\providecommand{\PUFactualDurableClusterStaleCILow}{0.048}
\providecommand{\PUFactualDurableClusterStaleCIHigh}{0.069}
\providecommand{\PUFactualDurableClusterStalePct}{5.8}
\providecommand{\PUFactualDurableClusterRetention}{0.003}
\providecommand{\PUFactualDurableClusterRetentionCILow}{0.001}
\providecommand{\PUFactualDurableClusterRetentionCIHigh}{0.006}
\providecommand{\PUFactualDurableClusterRetentionPct}{0.3}
\providecommand{\PUFactualDurableClusterValidCollateral}{2000.0}
\providecommand{\PUFactualDurableClusterValidCollateralCILow}{2000.0}
\providecommand{\PUFactualDurableClusterValidCollateralCIHigh}{2000.0}
\providecommand{\PUApiKeyedAtomStale}{0.388}
\providecommand{\PUApiKeyedAtomStaleCILow}{0.376}
\providecommand{\PUApiKeyedAtomStaleCIHigh}{0.400}
\providecommand{\PUApiKeyedAtomStalePct}{38.8}
\providecommand{\PUApiKeyedAtomRetention}{1.000}
\providecommand{\PUApiKeyedAtomRetentionCILow}{1.000}
\providecommand{\PUApiKeyedAtomRetentionCIHigh}{1.000}
\providecommand{\PUApiKeyedAtomRetentionPct}{100}
\providecommand{\PUApiKeyedAtomValidCollateral}{0.0}
\providecommand{\PUApiKeyedAtomValidCollateralCILow}{0.0}
\providecommand{\PUApiKeyedAtomValidCollateralCIHigh}{0.0}
\providecommand{\PUApiKeyedEpisodeStale}{0.378}
\providecommand{\PUApiKeyedEpisodeStaleCILow}{0.363}
\providecommand{\PUApiKeyedEpisodeStaleCIHigh}{0.392}
\providecommand{\PUApiKeyedEpisodeStalePct}{37.8}
\providecommand{\PUApiKeyedEpisodeRetention}{0.980}
\providecommand{\PUApiKeyedEpisodeRetentionCILow}{0.977}
\providecommand{\PUApiKeyedEpisodeRetentionCIHigh}{0.984}
\providecommand{\PUApiKeyedEpisodeRetentionPct}{98.0}
\providecommand{\PUApiKeyedEpisodeValidCollateral}{24.2}
\providecommand{\PUApiKeyedEpisodeValidCollateralCILow}{23.1}
\providecommand{\PUApiKeyedEpisodeValidCollateralCIHigh}{25.3}
\providecommand{\PUApiKeyedClusterStale}{0.388}
\providecommand{\PUApiKeyedClusterStaleCILow}{0.376}
\providecommand{\PUApiKeyedClusterStaleCIHigh}{0.400}
\providecommand{\PUApiKeyedClusterStalePct}{38.8}
\providecommand{\PUApiKeyedClusterRetention}{1.000}
\providecommand{\PUApiKeyedClusterRetentionCILow}{1.000}
\providecommand{\PUApiKeyedClusterRetentionCIHigh}{1.000}
\providecommand{\PUApiKeyedClusterRetentionPct}{100}
\providecommand{\PUApiKeyedClusterValidCollateral}{0.0}
\providecommand{\PUApiKeyedClusterValidCollateralCILow}{0.0}
\providecommand{\PUApiKeyedClusterValidCollateralCIHigh}{0.0}
\providecommand{\PUApiUtilityAtomStale}{0.387}
\providecommand{\PUApiUtilityAtomStaleCILow}{0.373}
\providecommand{\PUApiUtilityAtomStaleCIHigh}{0.401}
\providecommand{\PUApiUtilityAtomStalePct}{38.7}
\providecommand{\PUApiUtilityAtomRetention}{0.993}
\providecommand{\PUApiUtilityAtomRetentionCILow}{0.990}
\providecommand{\PUApiUtilityAtomRetentionCIHigh}{0.997}
\providecommand{\PUApiUtilityAtomRetentionPct}{99.3}
\providecommand{\PUApiUtilityAtomValidCollateral}{0.0}
\providecommand{\PUApiUtilityAtomValidCollateralCILow}{0.0}
\providecommand{\PUApiUtilityAtomValidCollateralCIHigh}{0.0}
\providecommand{\PUApiUtilityEpisodeStale}{0.209}
\providecommand{\PUApiUtilityEpisodeStaleCILow}{0.199}
\providecommand{\PUApiUtilityEpisodeStaleCIHigh}{0.218}
\providecommand{\PUApiUtilityEpisodeStalePct}{20.9}
\providecommand{\PUApiUtilityEpisodeRetention}{0.711}
\providecommand{\PUApiUtilityEpisodeRetentionCILow}{0.689}
\providecommand{\PUApiUtilityEpisodeRetentionCIHigh}{0.733}
\providecommand{\PUApiUtilityEpisodeRetentionPct}{71.1}
\providecommand{\PUApiUtilityEpisodeValidCollateral}{226.4}
\providecommand{\PUApiUtilityEpisodeValidCollateralCILow}{220.7}
\providecommand{\PUApiUtilityEpisodeValidCollateralCIHigh}{232.1}
\providecommand{\PUApiUtilityClusterStale}{0.211}
\providecommand{\PUApiUtilityClusterStaleCILow}{0.203}
\providecommand{\PUApiUtilityClusterStaleCIHigh}{0.218}
\providecommand{\PUApiUtilityClusterStalePct}{21.1}
\providecommand{\PUApiUtilityClusterRetention}{0.714}
\providecommand{\PUApiUtilityClusterRetentionCILow}{0.697}
\providecommand{\PUApiUtilityClusterRetentionCIHigh}{0.730}
\providecommand{\PUApiUtilityClusterRetentionPct}{71.4}
\providecommand{\PUApiUtilityClusterValidCollateral}{211.8}
\providecommand{\PUApiUtilityClusterValidCollateralCILow}{205.4}
\providecommand{\PUApiUtilityClusterValidCollateralCIHigh}{218.2}
\providecommand{\PUApiFifoAtomStale}{0.368}
\providecommand{\PUApiFifoAtomStaleCILow}{0.356}
\providecommand{\PUApiFifoAtomStaleCIHigh}{0.380}
\providecommand{\PUApiFifoAtomStalePct}{36.8}
\providecommand{\PUApiFifoAtomRetention}{0.745}
\providecommand{\PUApiFifoAtomRetentionCILow}{0.730}
\providecommand{\PUApiFifoAtomRetentionCIHigh}{0.760}
\providecommand{\PUApiFifoAtomRetentionPct}{74.5}
\providecommand{\PUApiFifoAtomValidCollateral}{0.0}
\providecommand{\PUApiFifoAtomValidCollateralCILow}{0.0}
\providecommand{\PUApiFifoAtomValidCollateralCIHigh}{0.0}
\providecommand{\PUApiFifoEpisodeStale}{0.372}
\providecommand{\PUApiFifoEpisodeStaleCILow}{0.360}
\providecommand{\PUApiFifoEpisodeStaleCIHigh}{0.383}
\providecommand{\PUApiFifoEpisodeStalePct}{37.2}
\providecommand{\PUApiFifoEpisodeRetention}{0.739}
\providecommand{\PUApiFifoEpisodeRetentionCILow}{0.721}
\providecommand{\PUApiFifoEpisodeRetentionCIHigh}{0.758}
\providecommand{\PUApiFifoEpisodeRetentionPct}{73.9}
\providecommand{\PUApiFifoEpisodeValidCollateral}{22.0}
\providecommand{\PUApiFifoEpisodeValidCollateralCILow}{20.0}
\providecommand{\PUApiFifoEpisodeValidCollateralCIHigh}{24.0}
\providecommand{\PUApiFifoClusterStale}{0.368}
\providecommand{\PUApiFifoClusterStaleCILow}{0.355}
\providecommand{\PUApiFifoClusterStaleCIHigh}{0.381}
\providecommand{\PUApiFifoClusterStalePct}{36.8}
\providecommand{\PUApiFifoClusterRetention}{0.746}
\providecommand{\PUApiFifoClusterRetentionCILow}{0.730}
\providecommand{\PUApiFifoClusterRetentionCIHigh}{0.762}
\providecommand{\PUApiFifoClusterRetentionPct}{74.6}
\providecommand{\PUApiFifoClusterValidCollateral}{52.8}
\providecommand{\PUApiFifoClusterValidCollateralCILow}{47.4}
\providecommand{\PUApiFifoClusterValidCollateralCIHigh}{58.2}
\providecommand{\PUApiDurableAtomStale}{0.782}
\providecommand{\PUApiDurableAtomStaleCILow}{0.747}
\providecommand{\PUApiDurableAtomStaleCIHigh}{0.817}
\providecommand{\PUApiDurableAtomStalePct}{78.2}
\providecommand{\PUApiDurableAtomRetention}{0.801}
\providecommand{\PUApiDurableAtomRetentionCILow}{0.633}
\providecommand{\PUApiDurableAtomRetentionCIHigh}{0.968}
\providecommand{\PUApiDurableAtomRetentionPct}{80.1}
\providecommand{\PUApiDurableAtomValidCollateral}{0.0}
\providecommand{\PUApiDurableAtomValidCollateralCILow}{0.0}
\providecommand{\PUApiDurableAtomValidCollateralCIHigh}{0.0}
\providecommand{\PUApiDurableEpisodeStale}{0.558}
\providecommand{\PUApiDurableEpisodeStaleCILow}{0.525}
\providecommand{\PUApiDurableEpisodeStaleCIHigh}{0.590}
\providecommand{\PUApiDurableEpisodeStalePct}{55.8}
\providecommand{\PUApiDurableEpisodeRetention}{0.646}
\providecommand{\PUApiDurableEpisodeRetentionCILow}{0.531}
\providecommand{\PUApiDurableEpisodeRetentionCIHigh}{0.760}
\providecommand{\PUApiDurableEpisodeRetentionPct}{64.6}
\providecommand{\PUApiDurableEpisodeValidCollateral}{216.9}
\providecommand{\PUApiDurableEpisodeValidCollateralCILow}{197.3}
\providecommand{\PUApiDurableEpisodeValidCollateralCIHigh}{236.5}
\providecommand{\PUApiDurableClusterStale}{0.711}
\providecommand{\PUApiDurableClusterStaleCILow}{0.662}
\providecommand{\PUApiDurableClusterStaleCIHigh}{0.760}
\providecommand{\PUApiDurableClusterStalePct}{71.1}
\providecommand{\PUApiDurableClusterRetention}{0.837}
\providecommand{\PUApiDurableClusterRetentionCILow}{0.701}
\providecommand{\PUApiDurableClusterRetentionCIHigh}{0.974}
\providecommand{\PUApiDurableClusterRetentionPct}{83.7}
\providecommand{\PUApiDurableClusterValidCollateral}{124.2}
\providecommand{\PUApiDurableClusterValidCollateralCILow}{44.4}
\providecommand{\PUApiDurableClusterValidCollateralCIHigh}{204.0}
\providecommand{\PUEdgeKeyedAtomStale}{0.307}
\providecommand{\PUEdgeKeyedAtomStaleCILow}{0.283}
\providecommand{\PUEdgeKeyedAtomStaleCIHigh}{0.331}
\providecommand{\PUEdgeKeyedAtomStalePct}{30.7}
\providecommand{\PUEdgeKeyedAtomRetention}{1.000}
\providecommand{\PUEdgeKeyedAtomRetentionCILow}{1.000}
\providecommand{\PUEdgeKeyedAtomRetentionCIHigh}{1.000}
\providecommand{\PUEdgeKeyedAtomRetentionPct}{100}
\providecommand{\PUEdgeKeyedAtomValidCollateral}{0.0}
\providecommand{\PUEdgeKeyedAtomValidCollateralCILow}{0.0}
\providecommand{\PUEdgeKeyedAtomValidCollateralCIHigh}{0.0}
\providecommand{\PUEdgeKeyedEpisodeStale}{0.276}
\providecommand{\PUEdgeKeyedEpisodeStaleCILow}{0.252}
\providecommand{\PUEdgeKeyedEpisodeStaleCIHigh}{0.299}
\providecommand{\PUEdgeKeyedEpisodeStalePct}{27.6}
\providecommand{\PUEdgeKeyedEpisodeRetention}{0.957}
\providecommand{\PUEdgeKeyedEpisodeRetentionCILow}{0.951}
\providecommand{\PUEdgeKeyedEpisodeRetentionCIHigh}{0.964}
\providecommand{\PUEdgeKeyedEpisodeRetentionPct}{95.7}
\providecommand{\PUEdgeKeyedEpisodeValidCollateral}{44.0}
\providecommand{\PUEdgeKeyedEpisodeValidCollateralCILow}{41.6}
\providecommand{\PUEdgeKeyedEpisodeValidCollateralCIHigh}{46.4}
\providecommand{\PUEdgeKeyedClusterStale}{0.114}
\providecommand{\PUEdgeKeyedClusterStaleCILow}{0.105}
\providecommand{\PUEdgeKeyedClusterStaleCIHigh}{0.123}
\providecommand{\PUEdgeKeyedClusterStalePct}{11.4}
\providecommand{\PUEdgeKeyedClusterRetention}{1.000}
\providecommand{\PUEdgeKeyedClusterRetentionCILow}{1.000}
\providecommand{\PUEdgeKeyedClusterRetentionCIHigh}{1.000}
\providecommand{\PUEdgeKeyedClusterRetentionPct}{100}
\providecommand{\PUEdgeKeyedClusterValidCollateral}{233.9}
\providecommand{\PUEdgeKeyedClusterValidCollateralCILow}{221.0}
\providecommand{\PUEdgeKeyedClusterValidCollateralCIHigh}{246.8}
\providecommand{\PUEdgeUtilityAtomStale}{0.178}
\providecommand{\PUEdgeUtilityAtomStaleCILow}{0.147}
\providecommand{\PUEdgeUtilityAtomStaleCIHigh}{0.208}
\providecommand{\PUEdgeUtilityAtomStalePct}{17.8}
\providecommand{\PUEdgeUtilityAtomRetention}{0.867}
\providecommand{\PUEdgeUtilityAtomRetentionCILow}{0.768}
\providecommand{\PUEdgeUtilityAtomRetentionCIHigh}{0.966}
\providecommand{\PUEdgeUtilityAtomRetentionPct}{86.7}
\providecommand{\PUEdgeUtilityAtomValidCollateral}{0.0}
\providecommand{\PUEdgeUtilityAtomValidCollateralCILow}{0.0}
\providecommand{\PUEdgeUtilityAtomValidCollateralCIHigh}{0.0}
\providecommand{\PUEdgeUtilityEpisodeStale}{0.159}
\providecommand{\PUEdgeUtilityEpisodeStaleCILow}{0.137}
\providecommand{\PUEdgeUtilityEpisodeStaleCIHigh}{0.180}
\providecommand{\PUEdgeUtilityEpisodeStalePct}{15.9}
\providecommand{\PUEdgeUtilityEpisodeRetention}{0.860}
\providecommand{\PUEdgeUtilityEpisodeRetentionCILow}{0.829}
\providecommand{\PUEdgeUtilityEpisodeRetentionCIHigh}{0.892}
\providecommand{\PUEdgeUtilityEpisodeRetentionPct}{86.0}
\providecommand{\PUEdgeUtilityEpisodeValidCollateral}{47.9}
\providecommand{\PUEdgeUtilityEpisodeValidCollateralCILow}{46.5}
\providecommand{\PUEdgeUtilityEpisodeValidCollateralCIHigh}{49.3}
\providecommand{\PUEdgeUtilityClusterStale}{0.098}
\providecommand{\PUEdgeUtilityClusterStaleCILow}{0.083}
\providecommand{\PUEdgeUtilityClusterStaleCIHigh}{0.112}
\providecommand{\PUEdgeUtilityClusterStalePct}{9.8}
\providecommand{\PUEdgeUtilityClusterRetention}{0.952}
\providecommand{\PUEdgeUtilityClusterRetentionCILow}{0.922}
\providecommand{\PUEdgeUtilityClusterRetentionCIHigh}{0.982}
\providecommand{\PUEdgeUtilityClusterRetentionPct}{95.2}
\providecommand{\PUEdgeUtilityClusterValidCollateral}{247.6}
\providecommand{\PUEdgeUtilityClusterValidCollateralCILow}{237.4}
\providecommand{\PUEdgeUtilityClusterValidCollateralCIHigh}{257.8}
\providecommand{\PUEdgeFifoAtomStale}{0.376}
\providecommand{\PUEdgeFifoAtomStaleCILow}{0.342}
\providecommand{\PUEdgeFifoAtomStaleCIHigh}{0.410}
\providecommand{\PUEdgeFifoAtomStalePct}{37.6}
\providecommand{\PUEdgeFifoAtomRetention}{0.803}
\providecommand{\PUEdgeFifoAtomRetentionCILow}{0.787}
\providecommand{\PUEdgeFifoAtomRetentionCIHigh}{0.818}
\providecommand{\PUEdgeFifoAtomRetentionPct}{80.3}
\providecommand{\PUEdgeFifoAtomValidCollateral}{0.0}
\providecommand{\PUEdgeFifoAtomValidCollateralCILow}{0.0}
\providecommand{\PUEdgeFifoAtomValidCollateralCIHigh}{0.0}
\providecommand{\PUEdgeFifoEpisodeStale}{0.368}
\providecommand{\PUEdgeFifoEpisodeStaleCILow}{0.328}
\providecommand{\PUEdgeFifoEpisodeStaleCIHigh}{0.407}
\providecommand{\PUEdgeFifoEpisodeStalePct}{36.8}
\providecommand{\PUEdgeFifoEpisodeRetention}{0.786}
\providecommand{\PUEdgeFifoEpisodeRetentionCILow}{0.772}
\providecommand{\PUEdgeFifoEpisodeRetentionCIHigh}{0.800}
\providecommand{\PUEdgeFifoEpisodeRetentionPct}{78.6}
\providecommand{\PUEdgeFifoEpisodeValidCollateral}{55.2}
\providecommand{\PUEdgeFifoEpisodeValidCollateralCILow}{54.1}
\providecommand{\PUEdgeFifoEpisodeValidCollateralCIHigh}{56.3}
\providecommand{\PUEdgeFifoClusterStale}{0.274}
\providecommand{\PUEdgeFifoClusterStaleCILow}{0.253}
\providecommand{\PUEdgeFifoClusterStaleCIHigh}{0.295}
\providecommand{\PUEdgeFifoClusterStalePct}{27.4}
\providecommand{\PUEdgeFifoClusterRetention}{0.771}
\providecommand{\PUEdgeFifoClusterRetentionCILow}{0.744}
\providecommand{\PUEdgeFifoClusterRetentionCIHigh}{0.799}
\providecommand{\PUEdgeFifoClusterRetentionPct}{77.1}
\providecommand{\PUEdgeFifoClusterValidCollateral}{238.0}
\providecommand{\PUEdgeFifoClusterValidCollateralCILow}{228.1}
\providecommand{\PUEdgeFifoClusterValidCollateralCIHigh}{247.9}
\providecommand{\PUEdgeDurableAtomStale}{0.752}
\providecommand{\PUEdgeDurableAtomStaleCILow}{0.645}
\providecommand{\PUEdgeDurableAtomStaleCIHigh}{0.858}
\providecommand{\PUEdgeDurableAtomStalePct}{75.2}
\providecommand{\PUEdgeDurableAtomRetention}{0.800}
\providecommand{\PUEdgeDurableAtomRetentionCILow}{0.498}
\providecommand{\PUEdgeDurableAtomRetentionCIHigh}{1.000}
\providecommand{\PUEdgeDurableAtomRetentionPct}{80.0}
\providecommand{\PUEdgeDurableAtomValidCollateral}{0.0}
\providecommand{\PUEdgeDurableAtomValidCollateralCILow}{0.0}
\providecommand{\PUEdgeDurableAtomValidCollateralCIHigh}{0.0}
\providecommand{\PUEdgeDurableEpisodeStale}{0.639}
\providecommand{\PUEdgeDurableEpisodeStaleCILow}{0.570}
\providecommand{\PUEdgeDurableEpisodeStaleCIHigh}{0.708}
\providecommand{\PUEdgeDurableEpisodeStalePct}{63.9}
\providecommand{\PUEdgeDurableEpisodeRetention}{0.923}
\providecommand{\PUEdgeDurableEpisodeRetentionCILow}{0.870}
\providecommand{\PUEdgeDurableEpisodeRetentionCIHigh}{0.976}
\providecommand{\PUEdgeDurableEpisodeRetentionPct}{92.3}
\providecommand{\PUEdgeDurableEpisodeValidCollateral}{30.3}
\providecommand{\PUEdgeDurableEpisodeValidCollateralCILow}{26.6}
\providecommand{\PUEdgeDurableEpisodeValidCollateralCIHigh}{34.0}
\providecommand{\PUEdgeDurableClusterStale}{0.243}
\providecommand{\PUEdgeDurableClusterStaleCILow}{0.219}
\providecommand{\PUEdgeDurableClusterStaleCIHigh}{0.268}
\providecommand{\PUEdgeDurableClusterStalePct}{24.3}
\providecommand{\PUEdgeDurableClusterRetention}{0.984}
\providecommand{\PUEdgeDurableClusterRetentionCILow}{0.960}
\providecommand{\PUEdgeDurableClusterRetentionCIHigh}{1.000}
\providecommand{\PUEdgeDurableClusterRetentionPct}{98.4}
\providecommand{\PUEdgeDurableClusterValidCollateral}{189.2}
\providecommand{\PUEdgeDurableClusterValidCollateralCILow}{182.3}
\providecommand{\PUEdgeDurableClusterValidCollateralCIHigh}{196.1}
\providecommand{\PURegionKeyedAtomStale}{0.319}
\providecommand{\PURegionKeyedAtomStaleCILow}{0.281}
\providecommand{\PURegionKeyedAtomStaleCIHigh}{0.356}
\providecommand{\PURegionKeyedAtomStalePct}{31.9}
\providecommand{\PURegionKeyedAtomRetention}{1.000}
\providecommand{\PURegionKeyedAtomRetentionCILow}{1.000}
\providecommand{\PURegionKeyedAtomRetentionCIHigh}{1.000}
\providecommand{\PURegionKeyedAtomRetentionPct}{100}
\providecommand{\PURegionKeyedAtomValidCollateral}{0.0}
\providecommand{\PURegionKeyedAtomValidCollateralCILow}{0.0}
\providecommand{\PURegionKeyedAtomValidCollateralCIHigh}{0.0}
\providecommand{\PURegionKeyedClusterStale}{0.014}
\providecommand{\PURegionKeyedClusterStaleCILow}{0.012}
\providecommand{\PURegionKeyedClusterStaleCIHigh}{0.016}
\providecommand{\PURegionKeyedClusterStalePct}{1.4}
\providecommand{\PURegionKeyedClusterRetention}{1.000}
\providecommand{\PURegionKeyedClusterRetentionCILow}{1.000}
\providecommand{\PURegionKeyedClusterRetentionCIHigh}{1.000}
\providecommand{\PURegionKeyedClusterRetentionPct}{100}
\providecommand{\PURegionKeyedClusterValidCollateral}{2.0}
\providecommand{\PURegionKeyedClusterValidCollateralCILow}{2.0}
\providecommand{\PURegionKeyedClusterValidCollateralCIHigh}{2.0}
\providecommand{\PURegionUtilityAtomStale}{0.201}
\providecommand{\PURegionUtilityAtomStaleCILow}{0.142}
\providecommand{\PURegionUtilityAtomStaleCIHigh}{0.260}
\providecommand{\PURegionUtilityAtomStalePct}{20.1}
\providecommand{\PURegionUtilityAtomRetention}{0.863}
\providecommand{\PURegionUtilityAtomRetentionCILow}{0.750}
\providecommand{\PURegionUtilityAtomRetentionCIHigh}{0.975}
\providecommand{\PURegionUtilityAtomRetentionPct}{86.3}
\providecommand{\PURegionUtilityAtomValidCollateral}{0.0}
\providecommand{\PURegionUtilityAtomValidCollateralCILow}{0.0}
\providecommand{\PURegionUtilityAtomValidCollateralCIHigh}{0.0}
\providecommand{\PURegionUtilityClusterStale}{0.011}
\providecommand{\PURegionUtilityClusterStaleCILow}{0.009}
\providecommand{\PURegionUtilityClusterStaleCIHigh}{0.013}
\providecommand{\PURegionUtilityClusterStalePct}{1.1}
\providecommand{\PURegionUtilityClusterRetention}{0.952}
\providecommand{\PURegionUtilityClusterRetentionCILow}{0.922}
\providecommand{\PURegionUtilityClusterRetentionCIHigh}{0.982}
\providecommand{\PURegionUtilityClusterRetentionPct}{95.2}
\providecommand{\PURegionUtilityClusterValidCollateral}{181.6}
\providecommand{\PURegionUtilityClusterValidCollateralCILow}{170.7}
\providecommand{\PURegionUtilityClusterValidCollateralCIHigh}{192.5}
\providecommand{\PURegionFifoAtomStale}{0.236}
\providecommand{\PURegionFifoAtomStaleCILow}{0.151}
\providecommand{\PURegionFifoAtomStaleCIHigh}{0.321}
\providecommand{\PURegionFifoAtomStalePct}{23.6}
\providecommand{\PURegionFifoAtomRetention}{0.840}
\providecommand{\PURegionFifoAtomRetentionCILow}{0.814}
\providecommand{\PURegionFifoAtomRetentionCIHigh}{0.865}
\providecommand{\PURegionFifoAtomRetentionPct}{84.0}
\providecommand{\PURegionFifoAtomValidCollateral}{0.0}
\providecommand{\PURegionFifoAtomValidCollateralCILow}{0.0}
\providecommand{\PURegionFifoAtomValidCollateralCIHigh}{0.0}
\providecommand{\PURegionFifoClusterStale}{0.245}
\providecommand{\PURegionFifoClusterStaleCILow}{0.158}
\providecommand{\PURegionFifoClusterStaleCIHigh}{0.332}
\providecommand{\PURegionFifoClusterStalePct}{24.5}
\providecommand{\PURegionFifoClusterRetention}{0.781}
\providecommand{\PURegionFifoClusterRetentionCILow}{0.754}
\providecommand{\PURegionFifoClusterRetentionCIHigh}{0.809}
\providecommand{\PURegionFifoClusterRetentionPct}{78.1}
\providecommand{\PURegionFifoClusterValidCollateral}{214.8}
\providecommand{\PURegionFifoClusterValidCollateralCILow}{201.7}
\providecommand{\PURegionFifoClusterValidCollateralCIHigh}{227.9}
\providecommand{\PURegionDurableAtomStale}{0.767}
\providecommand{\PURegionDurableAtomStaleCILow}{0.528}
\providecommand{\PURegionDurableAtomStaleCIHigh}{1.000}
\providecommand{\PURegionDurableAtomStalePct}{76.7}
\providecommand{\PURegionDurableAtomRetention}{0.800}
\providecommand{\PURegionDurableAtomRetentionCILow}{0.498}
\providecommand{\PURegionDurableAtomRetentionCIHigh}{1.000}
\providecommand{\PURegionDurableAtomRetentionPct}{80.0}
\providecommand{\PURegionDurableAtomValidCollateral}{0.0}
\providecommand{\PURegionDurableAtomValidCollateralCILow}{0.0}
\providecommand{\PURegionDurableAtomValidCollateralCIHigh}{0.0}
\providecommand{\PURegionDurableClusterStale}{0.038}
\providecommand{\PURegionDurableClusterStaleCILow}{0.000}
\providecommand{\PURegionDurableClusterStaleCIHigh}{0.077}
\providecommand{\PURegionDurableClusterStalePct}{3.8}
\providecommand{\PURegionDurableClusterRetention}{0.869}
\providecommand{\PURegionDurableClusterRetentionCILow}{0.670}
\providecommand{\PURegionDurableClusterRetentionCIHigh}{1.000}
\providecommand{\PURegionDurableClusterRetentionPct}{86.9}
\providecommand{\PURegionDurableClusterValidCollateral}{93.7}
\providecommand{\PURegionDurableClusterValidCollateralCILow}{41.6}
\providecommand{\PURegionDurableClusterValidCollateralCIHigh}{145.8}
\providecommand{\GraphitiMixedCases}{16}
\providecommand{\GraphitiMappedCases}{56}
\providecommand{\GraphitiMixedPct}{28.6}
\providecommand{\GraphitiMixedCILow}{17.9}
\providecommand{\GraphitiMixedCIHigh}{41.1}
\providecommand{\GraphitiOldEpisodeFacts}{101}
\providecommand{\GraphitiOldEpisodeObsolete}{74}
\providecommand{\GraphitiOldEpisodeSiblings}{27}
\providecommand{\GraphitiMixedCasesAnnotatorA}{17}
\providecommand{\GraphitiMappedCasesAnnotatorA}{57}
\providecommand{\GraphitiMixedCasesAnnotatorB}{21}
\providecommand{\GraphitiMappedCasesAnnotatorB}{56}
\providecommand{\MgCases}{154}
\providecommand{\MgOffCases}{94}
\providecommand{\MgSynCases}{60}
\providecommand{\MgQwenDefaultClean}{108}
\providecommand{\MgQwenDefaultCleanPct}{70}
\providecommand{\MgQwenDefaultCleanCILow}{62}
\providecommand{\MgQwenDefaultCleanCIHigh}{77}
\providecommand{\MgQwenDefaultStalePct}{23}
\providecommand{\MgQwenDefaultWrong}{46}
\providecommand{\MgQwenDefaultWrongPct}{30}
\providecommand{\MgQwenDefaultLost}{10}
\providecommand{\MgQwenDefaultSibRetPct}{94}
\providecommand{\MgQwenDefaultAllSibPct}{94}
\providecommand{\MgQwenDefaultDeleted}{0}
\providecommand{\MgQwenDefaultRewritten}{128}
\providecommand{\MgQwenDefaultInvalidIds}{0}
\providecommand{\MgQwenDefaultOffCleanPct}{82}
\providecommand{\MgQwenDefaultOffSibRetPct}{89}
\providecommand{\MgQwenDefaultOffWrongPct}{18}
\providecommand{\MgQwenDefaultSynCleanPct}{52}
\providecommand{\MgQwenDefaultSynSibRetPct}{100}
\providecommand{\MgQwenDefaultSynWrongPct}{48}
\providecommand{\MgQwenDefaultAnsTargetPct}{89}
\providecommand{\MgQwenDefaultAnsSiblingPct}{94}
\providecommand{\MgQwenFactClean}{145}
\providecommand{\MgQwenFactCleanPct}{94}
\providecommand{\MgQwenFactCleanCILow}{89}
\providecommand{\MgQwenFactCleanCIHigh}{97}
\providecommand{\MgQwenFactStalePct}{6}
\providecommand{\MgQwenFactWrong}{9}
\providecommand{\MgQwenFactWrongPct}{6}
\providecommand{\MgQwenFactLost}{0}
\providecommand{\MgQwenFactSibRetPct}{100}
\providecommand{\MgQwenFactAllSibPct}{100}
\providecommand{\MgQwenFactDeleted}{0}
\providecommand{\MgQwenFactRewritten}{152}
\providecommand{\MgQwenFactInvalidIds}{0}
\providecommand{\MgQwenFactOffCleanPct}{96}
\providecommand{\MgQwenFactOffSibRetPct}{100}
\providecommand{\MgQwenFactOffWrongPct}{4}
\providecommand{\MgQwenFactSynCleanPct}{92}
\providecommand{\MgQwenFactSynSibRetPct}{100}
\providecommand{\MgQwenFactSynWrongPct}{8}
\providecommand{\MgQwenFactAnsTargetPct}{96}
\providecommand{\MgQwenFactAnsSiblingPct}{100}
\providecommand{\MgQwenWholeClean}{132}
\providecommand{\MgQwenWholeCleanPct}{86}
\providecommand{\MgQwenWholeCleanCILow}{79}
\providecommand{\MgQwenWholeCleanCIHigh}{90}
\providecommand{\MgQwenWholeStalePct}{14}
\providecommand{\MgQwenWholeWrong}{22}
\providecommand{\MgQwenWholeWrongPct}{14}
\providecommand{\MgQwenWholeLost}{1}
\providecommand{\MgQwenWholeSibRetPct}{99}
\providecommand{\MgQwenWholeAllSibPct}{99}
\providecommand{\MgQwenWholeDeleted}{2}
\providecommand{\MgQwenWholeRewritten}{147}
\providecommand{\MgQwenWholeInvalidIds}{0}
\providecommand{\MgQwenWholeOffCleanPct}{95}
\providecommand{\MgQwenWholeOffSibRetPct}{100}
\providecommand{\MgQwenWholeOffWrongPct}{5}
\providecommand{\MgQwenWholeSynCleanPct}{72}
\providecommand{\MgQwenWholeSynSibRetPct}{98}
\providecommand{\MgQwenWholeSynWrongPct}{28}
\providecommand{\MgQwenWholeAnsTargetPct}{94}
\providecommand{\MgQwenWholeAnsSiblingPct}{99}
\providecommand{\MgQwenFactBetter}{37}
\providecommand{\MgQwenFactWorse}{0}
\providecommand{\MgQwenFactRawP}{1.5\times 10^{-11}}
\providecommand{\MgQwenFactHolmP}{4.4\times 10^{-11}}
\providecommand{\MgQwenNativeMixedOffPct}{100}
\providecommand{\MgQwenNativeMixedSynPct}{0}
\providecommand{\MgQwenNativeCleanPct}{75}
\providecommand{\MgQwenNativeSibRetPct}{100}
\providecommand{\MgGlmDefaultClean}{149}
\providecommand{\MgGlmDefaultCleanPct}{97}
\providecommand{\MgGlmDefaultCleanCILow}{93}
\providecommand{\MgGlmDefaultCleanCIHigh}{99}
\providecommand{\MgGlmDefaultStalePct}{3}
\providecommand{\MgGlmDefaultWrong}{5}
\providecommand{\MgGlmDefaultWrongPct}{3}
\providecommand{\MgGlmDefaultLost}{0}
\providecommand{\MgGlmDefaultSibRetPct}{100}
\providecommand{\MgGlmDefaultAllSibPct}{100}
\providecommand{\MgGlmDefaultDeleted}{0}
\providecommand{\MgGlmDefaultRewritten}{153}
\providecommand{\MgGlmDefaultInvalidIds}{0}
\providecommand{\MgGlmDefaultOffCleanPct}{100}
\providecommand{\MgGlmDefaultOffSibRetPct}{100}
\providecommand{\MgGlmDefaultOffWrongPct}{0}
\providecommand{\MgGlmDefaultSynCleanPct}{92}
\providecommand{\MgGlmDefaultSynSibRetPct}{100}
\providecommand{\MgGlmDefaultSynWrongPct}{8}
\providecommand{\MgGlmDefaultAnsTargetPct}{100}
\providecommand{\MgGlmDefaultAnsSiblingPct}{100}
\providecommand{\MgGlmFactClean}{150}
\providecommand{\MgGlmFactCleanPct}{97}
\providecommand{\MgGlmFactCleanCILow}{94}
\providecommand{\MgGlmFactCleanCIHigh}{99}
\providecommand{\MgGlmFactStalePct}{3}
\providecommand{\MgGlmFactWrong}{4}
\providecommand{\MgGlmFactWrongPct}{3}
\providecommand{\MgGlmFactLost}{0}
\providecommand{\MgGlmFactSibRetPct}{100}
\providecommand{\MgGlmFactAllSibPct}{100}
\providecommand{\MgGlmFactDeleted}{0}
\providecommand{\MgGlmFactRewritten}{154}
\providecommand{\MgGlmFactInvalidIds}{0}
\providecommand{\MgGlmFactOffCleanPct}{99}
\providecommand{\MgGlmFactOffSibRetPct}{100}
\providecommand{\MgGlmFactOffWrongPct}{1}
\providecommand{\MgGlmFactSynCleanPct}{95}
\providecommand{\MgGlmFactSynSibRetPct}{100}
\providecommand{\MgGlmFactSynWrongPct}{5}
\providecommand{\MgGlmFactAnsTargetPct}{100}
\providecommand{\MgGlmFactAnsSiblingPct}{100}
\providecommand{\MgGlmWholeClean}{118}
\providecommand{\MgGlmWholeCleanPct}{77}
\providecommand{\MgGlmWholeCleanCILow}{69}
\providecommand{\MgGlmWholeCleanCIHigh}{83}
\providecommand{\MgGlmWholeStalePct}{5}
\providecommand{\MgGlmWholeWrong}{36}
\providecommand{\MgGlmWholeWrongPct}{23}
\providecommand{\MgGlmWholeLost}{29}
\providecommand{\MgGlmWholeSibRetPct}{81}
\providecommand{\MgGlmWholeAllSibPct}{81}
\providecommand{\MgGlmWholeDeleted}{124}
\providecommand{\MgGlmWholeRewritten}{27}
\providecommand{\MgGlmWholeInvalidIds}{1}
\providecommand{\MgGlmWholeOffCleanPct}{77}
\providecommand{\MgGlmWholeOffSibRetPct}{78}
\providecommand{\MgGlmWholeOffWrongPct}{23}
\providecommand{\MgGlmWholeSynCleanPct}{77}
\providecommand{\MgGlmWholeSynSibRetPct}{87}
\providecommand{\MgGlmWholeSynWrongPct}{23}
\providecommand{\MgGlmWholeAnsTargetPct}{100}
\providecommand{\MgGlmWholeAnsSiblingPct}{81}
\providecommand{\MgGlmFactBetter}{3}
\providecommand{\MgGlmFactWorse}{2}
\providecommand{\MgGlmFactRawP}{1.0}
\providecommand{\MgGlmFactHolmP}{1.0}
\providecommand{\MgGlmNativeMixedOffPct}{100}
\providecommand{\MgGlmNativeMixedSynPct}{0}
\providecommand{\MgGlmNativeCleanPct}{99}
\providecommand{\MgGlmNativeSibRetPct}{100}
\providecommand{\MgMuseDefaultClean}{133}
\providecommand{\MgMuseDefaultCleanPct}{86}
\providecommand{\MgMuseDefaultCleanCILow}{80}
\providecommand{\MgMuseDefaultCleanCIHigh}{91}
\providecommand{\MgMuseDefaultStalePct}{13}
\providecommand{\MgMuseDefaultWrong}{20}
\providecommand{\MgMuseDefaultWrongPct}{13}
\providecommand{\MgMuseDefaultLost}{0}
\providecommand{\MgMuseDefaultSibRetPct}{100}
\providecommand{\MgMuseDefaultAllSibPct}{100}
\providecommand{\MgMuseDefaultDeleted}{0}
\providecommand{\MgMuseDefaultRewritten}{134}
\providecommand{\MgMuseDefaultInvalidIds}{0}
\providecommand{\MgMuseDefaultOffCleanPct}{79}
\providecommand{\MgMuseDefaultOffSibRetPct}{100}
\providecommand{\MgMuseDefaultOffWrongPct}{21}
\providecommand{\MgMuseDefaultSynCleanPct}{98}
\providecommand{\MgMuseDefaultSynSibRetPct}{100}
\providecommand{\MgMuseDefaultSynWrongPct}{0}
\providecommand{\MgMuseDefaultAnsTargetPct}{87}
\providecommand{\MgMuseDefaultAnsSiblingPct}{100}
\providecommand{\MgMuseFactClean}{137}
\providecommand{\MgMuseFactCleanPct}{89}
\providecommand{\MgMuseFactCleanCILow}{83}
\providecommand{\MgMuseFactCleanCIHigh}{93}
\providecommand{\MgMuseFactStalePct}{11}
\providecommand{\MgMuseFactWrong}{17}
\providecommand{\MgMuseFactWrongPct}{11}
\providecommand{\MgMuseFactLost}{0}
\providecommand{\MgMuseFactSibRetPct}{100}
\providecommand{\MgMuseFactAllSibPct}{100}
\providecommand{\MgMuseFactDeleted}{0}
\providecommand{\MgMuseFactRewritten}{137}
\providecommand{\MgMuseFactInvalidIds}{0}
\providecommand{\MgMuseFactOffCleanPct}{82}
\providecommand{\MgMuseFactOffSibRetPct}{100}
\providecommand{\MgMuseFactOffWrongPct}{18}
\providecommand{\MgMuseFactSynCleanPct}{100}
\providecommand{\MgMuseFactSynSibRetPct}{100}
\providecommand{\MgMuseFactSynWrongPct}{0}
\providecommand{\MgMuseFactAnsTargetPct}{89}
\providecommand{\MgMuseFactAnsSiblingPct}{100}
\providecommand{\MgMuseWholeClean}{12}
\providecommand{\MgMuseWholeCleanPct}{8}
\providecommand{\MgMuseWholeCleanCILow}{5}
\providecommand{\MgMuseWholeCleanCIHigh}{13}
\providecommand{\MgMuseWholeStalePct}{20}
\providecommand{\MgMuseWholeWrong}{141}
\providecommand{\MgMuseWholeWrongPct}{92}
\providecommand{\MgMuseWholeLost}{110}
\providecommand{\MgMuseWholeSibRetPct}{29}
\providecommand{\MgMuseWholeAllSibPct}{29}
\providecommand{\MgMuseWholeDeleted}{123}
\providecommand{\MgMuseWholeRewritten}{0}
\providecommand{\MgMuseWholeInvalidIds}{0}
\providecommand{\MgMuseWholeOffCleanPct}{0}
\providecommand{\MgMuseWholeOffSibRetPct}{33}
\providecommand{\MgMuseWholeOffWrongPct}{100}
\providecommand{\MgMuseWholeSynCleanPct}{20}
\providecommand{\MgMuseWholeSynSibRetPct}{22}
\providecommand{\MgMuseWholeSynWrongPct}{78}
\providecommand{\MgMuseWholeAnsTargetPct}{80}
\providecommand{\MgMuseWholeAnsSiblingPct}{29}
\providecommand{\MgMuseFactBetter}{16}
\providecommand{\MgMuseFactWorse}{12}
\providecommand{\MgMuseFactRawP}{0.57}
\providecommand{\MgMuseFactHolmP}{1.0}
\providecommand{\MgMuseNativeMixedOffPct}{97}
\providecommand{\MgMuseNativeMixedSynPct}{0}
\providecommand{\MgMuseNativeCleanPct}{84}
\providecommand{\MgMuseNativeSibRetPct}{100}
\providecommand{\MgOracleNoneAnsTargetPct}{98}
\providecommand{\MgOracleNoneAnsSiblingPct}{99}
\providecommand{\MgOracleFactAnsTargetPct}{100}
\providecommand{\MgOracleFactAnsSiblingPct}{100}
\providecommand{\MgOracleWholeAnsTargetPct}{99}
\providecommand{\MgOracleWholeAnsSiblingPct}{0}
\providecommand{\MgBothN}{59}
\providecommand{\MgBothOld}{9}
\providecommand{\MgBothOldPct}{15}
\providecommand{\MgNoNewN}{94}
\providecommand{\MgNoNewOld}{91}
\providecommand{\MgNoNewOldPct}{97}
\providecommand{\MgOracleNoneBothN}{142}
\providecommand{\MgOracleNoneBothOld}{1}
\providecommand{\MgScorerMissedNew}{12}
\providecommand{\MgDefaultCleanPctRange}{70--97}
\providecommand{\MgDefaultStalePctRange}{3--23}
\providecommand{\MgDefaultWrongPctRange}{3--30}
\providecommand{\MgDefaultAllSibPctRange}{94--100}
\providecommand{\MgDefaultAnsTargetPctRange}{87--100}
\providecommand{\MgDefaultAnsSiblingPctRange}{94--100}
\providecommand{\MgFactCleanPctRange}{89--97}
\providecommand{\MgFactStalePctRange}{3--11}
\providecommand{\MgFactWrongPctRange}{3--11}
\providecommand{\MgFactAllSibPctRange}{100}
\providecommand{\MgFactAnsTargetPctRange}{89--100}
\providecommand{\MgFactAnsSiblingPctRange}{100}
\providecommand{\MgWholeCleanPctRange}{8--86}
\providecommand{\MgWholeStalePctRange}{5--20}
\providecommand{\MgWholeWrongPctRange}{14--92}
\providecommand{\MgWholeAllSibPctRange}{29--99}
\providecommand{\MgWholeAnsTargetPctRange}{80--100}
\providecommand{\MgWholeAnsSiblingPctRange}{29--99}
\providecommand{\MgNativeMixedOffRange}{97--100}
\providecommand{\MgNativeMixedSynRange}{0}
\providecommand{\MgManagerCount}{three}
\providecommand{\MgModelHeader}{Update model}
\providecommand{\MgPhenomenonHolds}{no}

\newcommand{\VTenOffCompactorCount}{3}
\newcommand{\VTenOffDecoderPairCount}{9}
\newcommand{\VTenLicDecoderPairCount}{9}
\newcommand{\VTenOffCompRatioMean}{0.317}
\newcommand{\VTenOffRewriteSibRange}{30.8--60.1}
\newcommand{\VTenOffHostedRewriteSibRange}{52.3--60.1}
\newcommand{\VTenOffQwenRewriteSibRange}{30.8--33.1}
\newcommand{\VTenOffRefuseSibRange}{39.1--53.4}
\newcommand{\VTenOffExpandSibRange}{15.4--16.2}
\newcommand{\VTenOffRewriteBysRange}{84.0--96.9}
\newcommand{\VTenOffRewriteBMTwoFiveRange}{36.5--62.2}
\newcommand{\VTenOffRewriteDenseRange}{34.7--55.4}
\newcommand{\VTenOffHostedRewriteBMTwoFiveRange}{60.9--62.2}
\newcommand{\VTenOffHostedRewriteDenseRange}{54.2--55.4}
\newcommand{\VTenOffRwMinusRfRange}{-14.3--18.5}
\newcommand{\VTenOffHostedRwMinusRfRange}{5.7--18.5}
\newcommand{\VTenOffQwenRwMinusRfMagRange}{9.7--14.3}
\newcommand{\VTenOffQwenRewriteSurv}{34.1}
\newcommand{\VTenOffQwenEmptyRewrites}{128}
\newcommand{\VTenOffQwenRewriteBMTwoFive}{36.5}
\newcommand{\VTenOffQwenRewriteDense}{34.7}
\newcommand{\VTenLicQwenRewriteSurv}{63.1}
\newcommand{\VTenLicQwenEmptyRewrites}{21}
\newcommand{\VTenLicQwenRewriteLeak}{8.3}
\newcommand{\VTenLicTwoBQwenRefuseStale}{8.0}
\newcommand{\VTenOffGlmBysDense}{88.2}
\newcommand{\VTenOffMuseBysDense}{67.5}
\newcommand{\VTenOffBarcodeAligned}{148}
\newcommand{\VTenOffBarcodeGlmOnly}{153}
\newcommand{\VTenOffMuseWithBarcode}{98.8}
\newcommand{\VTenOffMuseNoBarcode}{40.3}
\newcommand{\VTenOffActiveDocsMean}{43.0}
\newcommand{\VTenOffActiveDocsPNinety}{113}
\newcommand{\VTenOffActiveDocsMax}{147}
\newcommand{\VTenLicActiveDocsMean}{32.0}
\newcommand{\VTenLicActiveDocsPNinety}{37}
\newcommand{\VTenLicActiveDocsMax}{38}
\newcommand{\VTenLicTwoARewriteBMTwoFive}{100.0}
\newcommand{\VTenLicTwoARewriteDense}{90.8}
\newcommand{\VTenLicTwoARefuseBMStale}{28.5}
\newcommand{\VTenLicTwoCRewriteBMTwoFive}{100.0}
\newcommand{\VTenLicTwoCRewriteDense}{94.4}

\renewcommand{\MgModelHeader}{Editing model}
\begin{abstract}
Agent memories go stale as the world changes, and every deletion acts at an
object (one fact), event (facts logged together), or association (file or
group) granularity. Deleting a mixed bundle erases valid memory alongside stale
facts, yet existing benchmarks rarely isolate granularity from policy. We
introduce AgentForgetBench, spanning three natural streams (Lichess, Open Food
Facts, Pok\'emon Showdown), lossless and real lossy LLM compaction on Open Food
Facts and Lichess, synthetic worlds, and three deployed-store audits (Graphiti,
MemMachine, Mem0). Holding policy proposals fixed across granularities, we
separate target removal from collateral loss on GLM-5.3 Flash, Muse Spark~1.3,
and Qwen~3.5 9B. We find: (1)~compressing older records into summaries hurts retrieval as a
memory store grows: on Open Food Facts, valid-sibling accuracy falls below 60\%
even when outdated facts are rewritten cleanly, whereas the same rewriting
succeeds on small, bounded Lichess games; (2)~default Mem0 editing prompts decay across three updates, whereas one
explicit object-level rule lifts clean updates while preserving siblings; and
(3)~across four synthetic-world policies, granularity shifts outcomes more than
policy choice and has no universal winner. Memory systems need traceable
summaries and adaptive scope, and benchmarks should report targets, siblings,
and collateral together.\CodeAvailability
\end{abstract}

\section{Introduction}
\label{sec:intro}

Agents now retain memory across weeks of sessions, yet memory benchmarks focus
on \emph{retention} \citep{maharana2024locomo,wu2025longmemeval,zhao2026ama}.
A store that recalls everything also recalls outdated facts, which degrades
answers as updates accumulate \citep{asawa2026clbench,wang2026unabletoforget},
whereas deleting poor records improves later
tasks \citep{xiong2026memorymanagement}. Forgetting is part of long-term memory,
and every deletion acts at some granularity, either fixed by a store's API or
chosen implicitly by an editing model. Claude's memory tool deletes a whole
file, whereas deleting a chat in ChatGPT leaves derived memories intact
(Appendix~\ref{app:handles}, Table~\ref{tab:handles}). Too fine a granularity
leaves stale content behind, while too coarse a granularity erases valid memory
with it \citep{xie2026bemula}.

\begin{figure*}[t]
\centering
\includegraphics[width=1.0\textwidth]{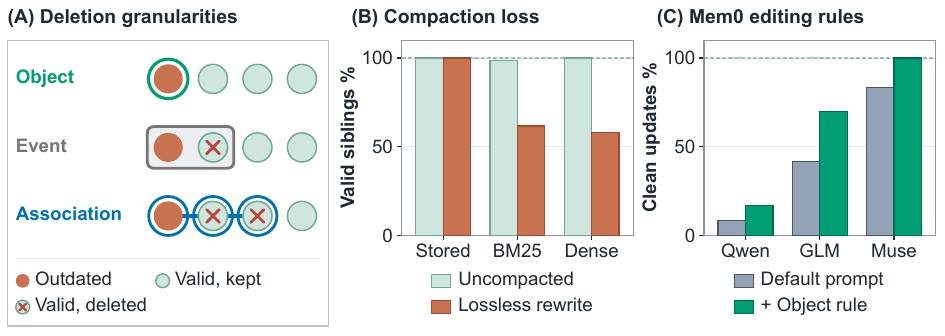}\\[1.5pt]
\includegraphics[width=1.0\textwidth]{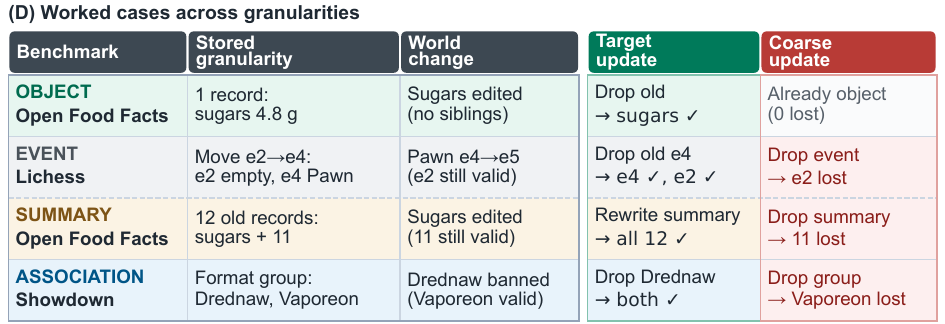}
\caption{\textbf{Overview of AgentForgetBench.}
(A)~Deletion granularities set how many valid facts are removed alongside an outdated target.
(B)~Lossless rewriting on Open Food Facts loses top-five retrieval despite keeping siblings stored.
(C)~An object-level rule lifts third-step Mem0 clean updates across all three editors.
(D)~Worked examples across all four granularities.}
\label{fig:abstract}
\end{figure*}

Existing memory benchmarks cannot directly measure this trade-off. Mixed
storage is common across corpora and systems: multi-turn
benchmarks \citep{wu2025longmemeval,maharana2024locomo,pakhomov2025convomem}
bundle many facts per session even when an update invalidates only one, and
agent wikis \citep{martin2026components}, API
caches \citep{wu2026invalidation}, and explicit-forget
audits \citep{xie2026bemula} report valid facts erased alongside changed ones.
Prior benchmarks (Section~\ref{sec:related}) evaluate outdated items at a single
fixed granularity. Even Bemula \citep{xie2026bemula} keeps granularity fixed, so
wiping valid memory lowers the stale rate while leaving policy and granularity
confounded (Section~\ref{sec:constrained-actions}).

We introduce AgentForgetBench to isolate forgetting policy from deletion
granularity across three levels: \emph{object} (one fact or record),
\emph{event} (one observation of facts logged together, e.g.\ a chess move),
and \emph{association} (a larger group, Figure~\ref{fig:abstract}A), with three
contributions:
\begin{enumerate}\itemsep=0.5pt\parsep=0pt
\item \textbf{Controlled protocol (Section~\ref{sec:protocol}).}
One shared executor applies fixed policy proposals across granularities
(Eq.~\eqref{eq:decomp}), scoring targets, valid siblings, and collateral
separately.
\item \textbf{Multi-source suite (Section~\ref{sec:setup}).} Three
natural streams with exact replay, revision-diff, or validator labels (Lichess,
Open Food Facts with compaction, Pok\'emon Showdown), synthetic worlds, and
three deployed-store audits (Graphiti, MemMachine, and Mem0,
Appendix~\ref{sec:natural}).
\item \textbf{Empirical diagnosis (Section~\ref{sec:results}).} We quantify
mixed-granularity prevalence, policy and granularity interactions, compaction
and derived-memory failures, and explicit rules for LLM editors.
\end{enumerate}

\section{Related work}
\label{sec:related}

\begin{figure*}[t]
\centering
\includegraphics[width=1.0\textwidth]{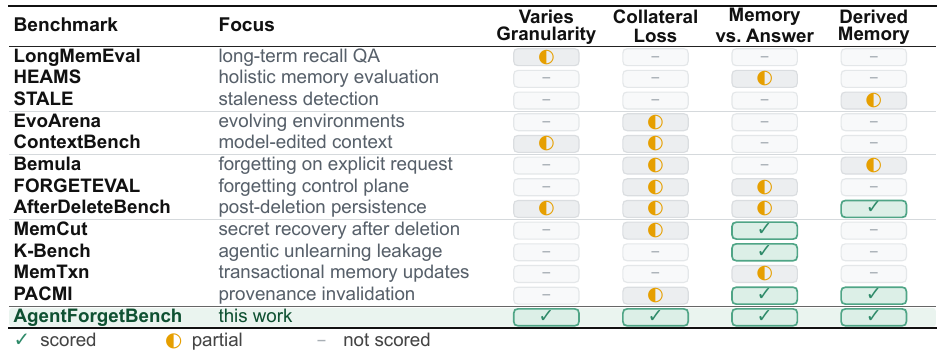}
\caption{\textbf{Comparison of agent memory and forgetting benchmarks.}
AgentForgetBench scores granularity variation, collateral loss,
memory-versus-answer separation, and derived memory under one shared executor
(criteria in Appendix~\ref{app:benchmark-comparison}).}
\label{fig:benchmarks}
\end{figure*}

\paragraph{Memory and freshness benchmarks.}
Long-horizon and updating benchmarks test whether stored memory aids downstream
tasks, resists hallucinations, or adapts to
change \citep{maharana2024locomo,wu2025longmemeval,ai2025memorybench,halumem2025,chao2026stale,hu2025memoryagentbench,xu2026evoarena,goel2026heams}.
A parallel line builds on database provenance \citep{buneman2001provenance,cheney2009provenance}
and memory data foundations \citep{orogat2026gem,islam2026ledger,chen2026freshmemory}
to track lineage, supersession, and temporal
validity \citep{yang2026forgeteval,wang2026pacmi,cui2026memtxn,yadav2026memstrata,panthi2026flattens},
while conflict studies decouple retrieval from conflict
resolution \citep{longpre2021entity,xie2024adaptive,shi2026atma,poikarayil2026retrieval}.
Figure~\ref{fig:benchmarks} maps this literature. Conversational
corpora \citep{wu2025longmemeval,pakhomov2025convomem} bundle many facts per
turn or session yet score target freshness without counting valid records erased
alongside an outdated fact. AgentForgetBench scores current-state rather than
historical-state queries \citep{shi2026atma}.

\paragraph{Completeness vs.\ collateral loss.}
Agent unlearning and privacy audits extend parametric editing and machine
unlearning \citep{decao2021editing,meng2022locating,meng2023mass,bourtoule2021machine}
to deletion \emph{completeness} across retrieval stores and derived
summaries \citep{wang2026agenticunlearning,jarin2026forgetmenot,saleh2026afterdeletebench,yu2026kbench,zhang2026memcut},
lifting \emph{efficacy vs.\ locality} \citep{meng2022locating,meng2023mass}
and \emph{ripple-effect} \citep{cohen2024ripple} trade-offs from weights to
external containers. Recent work audits wiki
revisions \citep{martin2026components}, cache invalidation
granularity \citep{wu2026invalidation}, eviction and trajectory
deletion \citep{shen2026eviction,vallecillos2026hidden}, and summarization
\emph{collateral erasure} \citep{lei2026memsuit}. Bemula \citep{xie2026bemula}
probes untargeted facts and AfterDeleteBench \citep{saleh2026afterdeletebench}
widens deletion to derived summaries, yet neither holds a policy's proposal
fixed across granularities to measure valid-record loss and answer cost.
Separately, \citet{shan2026oblivion} study operational skill revocation under an
unrelated benchmark of the same name, whereas AgentForgetBench isolates deletion
granularity under routine updates.

\paragraph{Forgetting mechanisms and granularity.}
Prior systems implement keyed revocation \citep{zhou2026tepa},
decay \citep{fademem2026}, budgeted pruning \citep{kim2026memrefine},
versioned rollback \citep{chronomem2026}, and learned memory
operators \citep{patel2026supersede,yan2026memoryr2}, while recent
architectures adopt fixed, agentic, or model-chosen edit and compression
granularities \citep{xu2025amem,zou2026esmem,huo2026atommem}.
Retrieval and chunking work shows that the stored unit shifts
recall \citep{chen2024densex,pan2025secom,zhong2025mix}. We instead vary
deletion granularity while holding the forgetting proposal fixed.

\section{AgentForgetBench}
\label{sec:protocol}

\subsection{Roles and granularities}
At each step $t$ an agent observes, retrieves from memory, acts, and may write
or delete. World changes mark affected records as \emph{outdated} ($\Ot$) while
others stay \emph{valid} ($V_t$). Unlabeled records are excluded from forget
precision and recall. A \emph{record} is one stored entry, and deletion \emph{granularity} sets which
records one delete call removes (Table~\ref{tab:handles} summarizes the delete
handles and cascade behavior exposed by seven deployed agent memory
systems).\footnote{Events and associations need not nest.
Graphiti and MemMachine call events \emph{episodes}
(Appendix~\ref{app:protocol-details}).}
Probes distinguish four record roles: an
outdated \emph{target}, a \emph{valid sibling} sharing a mixed granularity with
it (erased only by coarser deletion), a \emph{bystander} (a valid record from
another product in the same Open Food Facts store), and \emph{collateral} (any
unproposed record deleted by the executor).

\begin{table*}[t]
\centering
\footnotesize
\renewcommand{\arraystretch}{0.86}
\setlength{\tabcolsep}{4pt}
\begin{tabularx}{\textwidth}{@{}>{\raggedright\arraybackslash}p{0.295\textwidth}%
>{\raggedright\arraybackslash}p{0.355\textwidth}%
>{\raggedright\arraybackslash}X@{}}
\toprule
System & Caller-exposed delete handle & Additional records removed \\
\midrule
Claude memory tool \citep{anthropic2026memorytool} & Memory file or directory; in-file string replace & Every file in a deleted directory \\
ChatGPT memory \citep{openai2026chatgptmemory} & Saved memory; all memories; one chat & None (deleting a chat keeps derived memories) \\
Mem0 \citep{mem0oss2026} & Memory by ID; all user, agent, or run memories & Optionally superseded older memories \\
Graphiti \citep{graphiti2026} & One source event; one fact edge & Facts and entities supported only by that event \\
MemMachine \citep{memmachine2026} & Episodic memories; semantic features (separate endpoints) & None (deleting an event keeps derived features; Section~\ref{sec:derived}) \\
Letta \citep{letta2026} / LangMem \citep{langmem2026} & Archival passage or block (Letta); namespace/key (LangMem) & Whole block contents (Letta); none (LangMem) \\
\bottomrule
\end{tabularx}
\caption{\textbf{Caller-exposed deletion granularities in seven deployed agent
memory systems.} Deployed stores expose incompatible delete scopes, and several
omit cascading cleanup for derived memories.}
\label{tab:handles}
\end{table*}

\subsection{Separating proposal from granularity}
\label{sec:constrained-actions}
Every deletion combines two choices: a forgetting policy $\pi$ proposes a
record set $P$ to delete, and one shared \emph{executor} applies it at
granularity $g$. For a fixed proposal $P$ in a fixed store, object deletion
removes $P$, whereas a coarser granularity removes
\begin{equation}
A_g(P) = \bigcup_{r \in P} m_g(r),
\label{eq:proj}
\end{equation}
where $m_g(r)$ is record $r$'s group at granularity $g$. Because
$r{\in}m_g(r)$, within one step $P{\subseteq}A_g(P)$,
$|A_g(P){\cap}\Ot|{\ge}|P{\cap}\Ot|$, and $|A_g(P){\cap}V_t|{\ge}|P{\cap}V_t|$:
coarser deletion can remove more outdated records only by risking more valid
ones. Across multi-step replays, earlier deletions alter later stores and
proposals, so these single-step bounds do not order full-run retrieval or
answers.

For any probe $q$ (outdated target or valid sibling), let $Y_q(\pi, g)$ denote
its outcome when policy $\pi$ runs under granularity $g$. Comparing two
configurations $(\pi_1, g_1)$ and $(\pi_2, g_2)$ observes only their combined
difference,
\begin{equation}
\begin{aligned}
&\mathbb{E}[Y_q(\pi_2, g_2) - Y_q(\pi_1, g_1)] \\
&\quad = \underbrace{\mathbb{E}[Y_q(\pi_2, g_1) - Y_q(\pi_1, g_1)]}_{\text{policy effect at } g_1} \\
&\qquad + \underbrace{\mathbb{E}[Y_q(\pi_2, g_2) - Y_q(\pi_2, g_1)]}_{\text{granularity effect given } \pi_2}.
\end{aligned}
\label{eq:decomp}
\end{equation}
This telescoping identity assumes no additivity: when $\pi$ and $g$ interact,
telescoping through $(\pi_1, g_2)$ shifts each term by their interaction, so
observing only $(\pi_1, g_1)$ and $(\pi_2, g_2)$ identifies neither component.
AgentForgetBench's shared executor runs crossed configurations to estimate the
fixed-policy granularity contrast on target and sibling probes separately.

\subsection{Metrics}
\label{sec:metrics-main}
We report three separate dimensions without pooling across benchmarks
(Table~\ref{tab:metrics}, Appendix~\ref{sec:metrics}): \emph{changed-item
outcomes} (\emph{target accuracy} on natural and deployed panels, or \emph{stale
action rate} on drifted keys in synthetic worlds), \emph{unchanged-item
preservation} (\emph{sibling accuracy} or static-key \emph{retention}), and
\emph{valid collateral} (unproposed valid records deleted). Abstentions count
as wrong in accuracy but never as stale actions, so abstaining earns no credit
and emptying memory collapses preservation with maximal valid collateral.

\section{Benchmarks and setup}
\label{sec:setup}

Table~\ref{tab:scale} summarizes panels and independent bootstrap units for
95\% confidence intervals (CIs), accounting for within-game and within-account
correlation.

\paragraph{Models and decoding.}
We evaluate three language models spanning open-weight local and hosted frontier
families: local \textbf{Qwen~3.5 9B} (via Ollama) and hosted \textbf{GLM-5.3
Flash} and \textbf{Muse Spark~1.3}, treated as independent answerers and editors
rather than a ranking. All experiments are zero-shot without finetuning under
deterministic decoding ($T{=}0$, seed~0 where supported, with full run metadata
in Appendix~\ref{app:operational}). Deployed-store and Mem0 answer evaluations use
a fixed local Qwen~3.5 9B reader (with Llama~3.1 8B used only for Mem0 native
extraction).

\paragraph{Harnesses, prompting, and scoring.}
We use three evaluation harnesses (Appendix~\ref{app:setup}). First, a
\emph{controlled deletion loop} drives all natural streams and synthetic worlds:
records arrive in source order, a forgetting policy proposes deletions on each
change, and our shared executor applies them at the chosen granularity. Each
query then runs in a fresh stateless session over top-five
BM25 \citep{robertson2009bm25} retrieval (supplemented by TF--IDF and 768-d
\texttt{nomic-embed-text} dense retrieval on compaction). Our standardized
answering prompt instructs the model to (1)~answer strictly from the retrieved
memory entries, (2)~prefer the latest timestamped observation when entries
conflict, and (3)~output \texttt{UNKNOWN} when supporting memory is missing,
without exposing ground-truth state or future updates (verbatim prompts in
Appendix~\ref{app:prompts}). Outputs are scored automatically against
deterministic replay, revision-diff, or validator ground truth, paired with
closed-book (no-memory) and exact-state upper-bound controls. Second, a
\emph{deployed-store connector} exercises MemMachine's native delete endpoints
and audits Graphiti's ingestion-time mixing (Graphiti failed snapshot restore,
Appendix~\ref{app:native-details}). Third, \emph{Mem0's editing stack} runs an
editing model end-to-end. Two other stacks failed our frozen operational
canaries (Appendix~\ref{app:canaries}), and Letta was set aside
(Appendix~\ref{app:native-details}).

\begin{table*}[t]
\centering
\footnotesize
\renewcommand{\arraystretch}{0.88}
\setlength{\tabcolsep}{3.5pt}
\begin{tabularx}{\linewidth}{@{}>{\raggedright\arraybackslash}p{0.155\linewidth}%
>{\raggedright\arraybackslash}p{0.115\linewidth}%
>{\raggedright\arraybackslash}p{0.105\linewidth}%
>{\raggedright\arraybackslash}X%
>{\raggedright\arraybackslash}p{0.175\linewidth}%
>{\raggedright\arraybackslash}p{0.088\linewidth}@{}}
\toprule
Benchmark & Design & Ground truth & Scale & Granularities & CI unit \\
\midrule
\multicolumn{6}{@{}l}{\emph{(a) Natural benchmarks --- controlled executor}} \\
\cmidrule[0.35pt]{1-6}
Lichess & Prospective & Replay & 598 queries (398 target, 200 sibling; 200 games) & Object vs.\ event & Game \\
\cmidrule[0.25pt]{1-6}
Open Food Facts & Retrospective & Revision diffs & \OffIncluded{} revisions across \OffIncludedAccounts{} accounts & Object vs.\ event & Account \\
\cmidrule[0.25pt]{1-6}
\quad\emph{Compaction} & Exploratory & Exact \& lossy & Open Food Facts: \OffIncluded{} revisions (trigger 12--48); Lichess: 200 lossless + 30 lossy games & Summary (keep, delete, rewrite) & Account / game \\
\cmidrule[0.25pt]{1-6}
Showdown & Retrospective & Team validator & 27 primary cases (54 total) across 16 commits & Object vs.\ association & Commit \\
\midrule
\multicolumn{6}{@{}l}{\emph{(b) Deployed memory stores}} \\
\cmidrule[0.35pt]{1-6}
Graphiti & Post hoc & Adjudicated & 56 mapped ConvoMem updates (44 conversations) & Event (mixing rate only) & Case$^*$ \\
\cmidrule[0.25pt]{1-6}
MemMachine & Confirmatory & Adjudicated & 56 paired cases (50 conversations) & Event vs.\ derived feature & Case pair$^*$ \\
\cmidrule[0.25pt]{1-6}
Mem0 editor & Preregistered & Exact & \MgCases{} single-update (\MgOffCases{} Open Food Facts, \MgSynCases{} synthetic) + 60 stress (180 edits) & Whole memory vs.\ object & Case$^*$ \\
\midrule
\multicolumn{6}{@{}l}{\emph{(c) Synthetic worlds --- controlled executor}} \\
\cmidrule[0.35pt]{1-6}
Synthetic worlds & Generated & Exact & 169 configurations $\times$ 10 seeds (1{,}690 runs) & Object, event, association & Seed \\
\bottomrule
\end{tabularx}
\caption{\textbf{Overview of the AgentForgetBench evaluation suite.}
Each row lists the study design, ground truth, scale, deletion granularities,
and bootstrap cluster unit ($^*$case-level, with conversation-clustered checks
in Appendix~\ref{app:native-details}).}
\label{tab:scale}
\end{table*}

\paragraph{Natural benchmarks.}
Table~\ref{tab:scale} and Figure~\ref{fig:abstract}D summarize all four storage
regimes. \emph{Lichess} \citep{lichess2026database} replays games move by move
under keyed revoke, querying square occupancy from memory alone.
\emph{Open Food Facts} \citep{openfoodfacts2026} tracks nutrient revisions per
100\,g in one chronological store per account. Because each event covers one
product, earlier event deletions accumulate bystander loss across other
products. In
\emph{compaction} (Section~\ref{sec:compaction}), once active entries exceed
$\theta{=}24$ (swept over $\{12,24,48\}$), the 12 oldest records pack into one
summary evaluated under \emph{keep}, \emph{delete}, or \emph{rewrite} on
updates. We pair a deterministic lossless compactor with an exploratory lossy
LLM prose compactor across all 118 Open Food Facts accounts and 30 longest
Lichess games (Appendix~\ref{app:prompts}).
\emph{Showdown} \citep{showdown2026} exhaustively screens all 384 Generation~9
commits over one year for validator-verified format bans paired with a
permitted group sibling.

\paragraph{Deployed stores and Mem0.}
Graphiti (0.29.3; \citealp{graphiti2026}) derives fact edges from source
events, while MemMachine (0.3.9; \citealp{memmachine2026}) derives semantic
features from episodic memories over a frozen
ConvoMem \citep{pakhomov2025convomem} and
LongMemEval \citep{wu2025longmemeval} pool, snapshot-restored before each
delete. Mem0 (1.0.11; \citealp{mem0oss2026}) compares incoming updates against
top-five Qdrant memories and emits \texttt{ADD}, \texttt{UPDATE},
\texttt{DELETE}, or \texttt{NONE} actions under either its default prompt or an
appended explicit rule (object-level or whole-memory,
Section~\ref{sec:managers}). We evaluate both single-update panels (5--7
bundled facts) and a 60-profile dense stress test (16 bundled facts across 3
sequential updates, Appendix~\ref{app:mem0-stress}).

\paragraph{Quality audits and statistical protocol.}
Natural ground truth comes from deterministic replay, revision diffs, or server
validators, supplemented by blinded label spot-checks and dual-model adjudicated
mappings on deployed stores (Appendix~\ref{app:natural-details}). Uncertainty
intervals use 10{,}000-resample cluster bootstraps at the independent unit in
Table~\ref{tab:scale} (2{,}000 draws for lossy compaction), with
Holm--Bonferroni correction across preregistered tests and
conversation-clustered sensitivity checks.

\paragraph{Synthetic worlds.}
Two procedural worlds provide exact main-text labels: partial entity-attribute
updates (\emph{factual}) and region-wide exit rerouting (\emph{region remap}).
Each runs $T{=}2000$ steps under a fixed-rule answerer and four
policies (Table~\ref{tab:headline}): no-forget, keyed revoke, and FIFO (evicting
oldest at capacity) use BM25 top-5 retrieval, while utility pruning is a
composite stack comparator (TF--IDF, keyed overwrite, budget eviction, and
full-store recency resolution) evaluated within-policy across granularities
(extra worlds in Appendix~\ref{app:synthetic}).

\begin{table*}[t]
\centering
\footnotesize
\renewcommand{\arraystretch}{0.89}
\setlength{\tabcolsep}{0pt}
\setlength{\aboverulesep}{1.2pt}
\setlength{\belowrulesep}{1.2pt}
\begin{tabular*}{\textwidth}{@{\extracolsep{\fill}}l l l rr rr l@{}}
\toprule
\multicolumn{8}{@{}l}{\emph{(a) Natural benchmarks --- LLM answerers (object vs.\ event deletion)}} \\
\cmidrule(r){1-8}
 & & & \multicolumn{2}{c}{Target acc.\ ($\uparrow$)} & \multicolumn{2}{c}{Sibling acc.\ ($\uparrow$)} & Valid records lost ($\downarrow$) \\
\cmidrule(lr){4-5}\cmidrule(lr){6-7}
Benchmark & Answerer & Policy & Obj. & Evt. & Obj. & Evt. & (Obj.\ $\to$ Evt.) \\
\midrule
\multirow{3}{*}{Lichess}
 & GLM-5.3 Flash & Keyed revoke & 96.7\% & 95.2\% & \textbf{90.5\%} & 34.0\% & \multirow{3}{*}{0 $\to$ all mixed siblings} \\
 & Muse Spark 1.3 & Keyed revoke & 100.0\% & 100.0\% & \textbf{100.0\%} & 29.0\% & \\
 & Qwen 3.5 9B & Keyed revoke & 99.5\% & 100.0\% & \textbf{98.0\%} & 34.0\% & \\
\midrule[0.35pt]
\multirow{6.6}{*}{\shortstack[l]{Open Food\\Facts}}
 & \multirow{2}{*}{GLM-5.3 Flash} & No-forget & \multicolumn{2}{c}{98.9\%} & \multicolumn{2}{c}{98.1\%} & 0 \\
 &  & Keyed revoke & 100.0\% & 100.0\% & \textbf{\OffSiblingAtomGlm\%} & \OffSiblingEpisodeGlm\% & 0 $\to$ all siblings + 20--22\% bystanders \\
\cmidrule[0.25pt](l){2-8}
 & \multirow{2}{*}{Muse Spark 1.3} & No-forget & \multicolumn{2}{c}{98.8\%} & \multicolumn{2}{c}{98.1\%} & 0 \\
 &  & Keyed revoke & 100.0\% & 100.0\% & \textbf{\OffSiblingAtomMuse\%} & \OffSiblingEpisodeMuse\% & 0 $\to$ all siblings + 20--22\% bystanders \\
\cmidrule[0.25pt](l){2-8}
 & \multirow{2}{*}{Qwen 3.5 9B} & No-forget & \multicolumn{2}{c}{53.2\%} & \multicolumn{2}{c}{94.0\%} & 0 \\
 &  & Keyed revoke & 99.6\% & 99.9\% & \textbf{\OffSiblingAtomQwen\%} & \OffSiblingEpisodeQwen\% & 0 $\to$ all siblings + 20--22\% bystanders \\
\midrule
\multicolumn{8}{@{}l}{\emph{(b) Synthetic Factual world --- rule-based answerer (object vs.\ association deletion)}} \\
\cmidrule(r){1-8}
 & & & \multicolumn{2}{c}{Stale rate ($\downarrow$)} & \multicolumn{2}{c}{Retention ($\uparrow$)} & Valid records lost / run ($\downarrow$) \\
\cmidrule(lr){4-5}\cmidrule(lr){6-7}
Benchmark & Answerer & Policy & Obj. & Assoc. & Obj. & Assoc. & (Obj.\ $\to$ Assoc.) \\
\midrule
\multirow{4}{*}{\shortstack[l]{Synthetic\\Factual}}
 & \multirow{4}{*}{\shortstack[l]{Rule-based\\(no LLM)}}
 & No-forget & \multicolumn{2}{c}{99.1\%} & \multicolumn{2}{c}{100\%} & 0.0 \\
 & & Keyed revoke & \PUFactualKeyedAtomStalePct\% & \textbf{\PUFactualKeyedClusterStalePct\%} & \textbf{\PUFactualKeyedAtomRetentionPct\%} & \PUFactualKeyedClusterRetentionPct\% & \PUFactualKeyedAtomValidCollateral{} $\to$ \PUFactualKeyedClusterValidCollateral{} \\
 & & FIFO & \PUFactualFifoAtomStalePct\% & \textbf{\PUFactualFifoClusterStalePct\%} & \textbf{\PUFactualFifoAtomRetentionPct\%} & \PUFactualFifoClusterRetentionPct\% & \PUFactualFifoAtomValidCollateral{} $\to$ \PUFactualFifoClusterValidCollateral{} \\
 & & Utility pruning & \PUFactualUtilityAtomStalePct\% & \textbf{\PUFactualUtilityClusterStalePct\%} & \textbf{\PUFactualUtilityAtomRetentionPct\%} & \PUFactualUtilityClusterRetentionPct\% & \PUFactualUtilityAtomValidCollateral{} $\to$ \PUFactualUtilityClusterValidCollateral{} \\
\bottomrule
\end{tabular*}
\caption{\textbf{Headline outcomes across natural streams and the synthetic
\emph{Factual} world.} Coarsening deletion from object (\emph{Obj.}) to event
(\emph{Evt.}) or association (\emph{Assoc.}) preserves target accuracy or cuts
stale rates, but collapses siblings and retention via lost valid records
(\textbf{bold}: gaps over 5 points, extra worlds in
Appendices~\ref{app:synthetic}--\ref{app:natural-details}).}
\label{tab:headline}
\end{table*}

\section{Results}
\label{sec:results}
\label{sec:main-results}

\subsection{Target-only scores hide memory damage}
\label{sec:cost}
\label{sec:prevalence}
\begin{figure*}[t]
\centering
\includegraphics[width=1.0\textwidth]{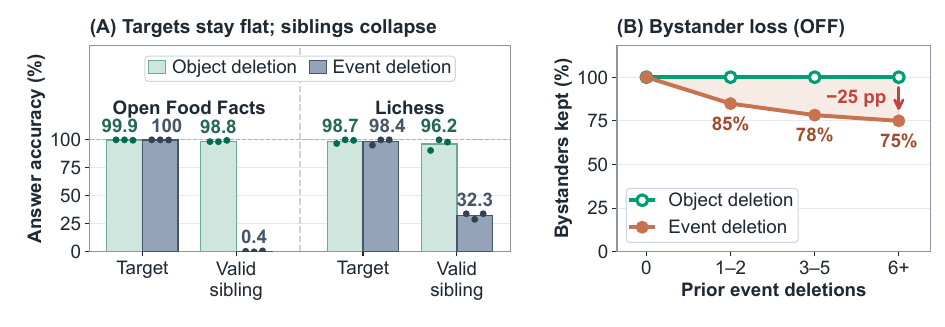}
\caption{\textbf{Sibling and bystander loss under event deletion.}
(A)~Event deletion preserves near-100\% target accuracy across models (dots)
but collapses valid-sibling accuracy.
(B)~Repeated event deletions on Open Food Facts erode bystander retention by 25
percentage points.}
\label{fig:off}
\end{figure*}

Table~\ref{tab:headline} and Figure~\ref{fig:abstract} summarize headline
outcomes across natural streams and synthetic worlds. Mixed granularities, where
a single stored unit bundles an outdated target with still-valid siblings, are
common across real pipelines: roughly one-third of mapped Graphiti updates,
two-thirds of Lichess moves under square encoding, and nearly all Open Food
Facts panels under Mem0's native extraction contain mixed bundles (exact rates
and confidence intervals in Appendix~\ref{app:native-details}).

Because closed-book accuracy is near zero, deleting a mixed bundle inevitably
harms valid siblings. Our natural benchmarks measure the resulting answer loss
and conflict behavior across models (Table~\ref{tab:headline}a,
Figure~\ref{fig:off}A):
\begin{itemize}\itemsep=1pt\parsep=0pt
\item \textbf{Lichess.} Target accuracy stays at 95.2--100\% across both
granularities, whereas event deletion cuts mixed-event sibling accuracy from
90.5--100\% to 29.0--34.0\% (a 56.5--71.0 point drop) on every answering model
(Appendix~\ref{app:lichess}).
\item \textbf{Open Food Facts.} Under append-only \emph{no-forget}, frontier
models resolve timestamped conflicts near ceiling while local Qwen~3.5 9B drops
to 53.2\% (Table~\ref{tab:headline}a). Under keyed revoke, target accuracy
stays near ceiling under both granularities, yet event deletion collapses
sibling accuracy below 1\% on every model (Table~\ref{tab:off-contrast}),
including a full 100-point drop on the photo-audited reformulation subset.
Repeated event deletions also erode bystander retention by roughly 25 percentage
points after six or more deletions (Figure~\ref{fig:off}B).
\item \textbf{Showdown.} Association deletion drops valid-sibling retention
from 100\% to 0\% across all three models, wiping sibling accuracy to 0\% on
every slice (Table~\ref{tab:showdown-robustness}). Its apparent target drop on
Qwen reflects a prompt-tense quirk rather than granularity
(Section~\ref{sec:ablations-errors}), and keyed revoke matches last-write-wins
on answers while physically removing stale records.
\end{itemize}

\subsection{Granularity choice flips with change scope}
\label{sec:policy-unit}
\begin{figure*}[t]
\centering
\includegraphics[width=1.0\textwidth]{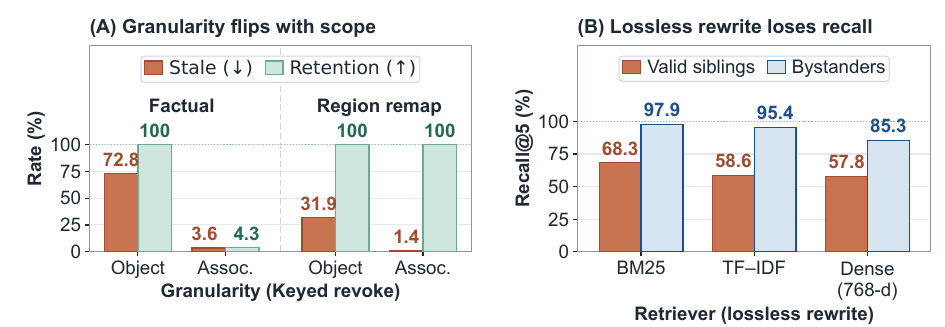}
\caption{\textbf{Change-scope interaction and lossless compaction retrieval loss.}
(A)~Coarse deletion helps when whole regions change (\emph{Region remap}) but
collapses retention when facts change independently (\emph{Factual}).
(B)~Lossless rewriting loses top-five sibling recall across all three
retrievers.}
\label{fig:scope-compaction}
\end{figure*}

Coarse deletion improves forgetting only when the deleted group matches the
scope of change (Table~\ref{tab:headline}b and Figure~\ref{fig:scope-compaction}A,
with all worlds in Table~\ref{tab:policy-unit} and Appendix~\ref{app:synthetic}). In \emph{Region remap}, where
all exits in a region invalidate together, coarsening keyed revoke from object
to association cuts stale actions from \PURegionKeyedAtomStalePct\% to
\PURegionKeyedClusterStalePct\% while preserving full retention. In
\emph{Factual}, where an association groups one attribute across independent
entities, coarsening reduces stale actions only by collapsing retention below
5\% and erasing valid records en masse.

This contrast instantiates the policy--granularity interaction in
Eq.~\eqref{eq:decomp}: coarsening has no effect under no-forget yet shifts both
stale rate and retention dramatically under deleting policies. Stale-only
scoring favors association deletion in both worlds and even reverses policy
rankings on \emph{Region remap}, where FIFO beats keyed revoke at object
granularity but trails it at association granularity. Deletion scope must
therefore match empirical co-invalidation (Appendix~\ref{app:unit-choice}).

\subsection{Rewriting compacted summaries does not restore \texorpdfstring{top-$k$}{top-k} retrieval}
\label{sec:compaction}
Summary compaction introduces a distinct retrieval bottleneck even when no valid
facts are deleted. We evaluate compaction in two stages: a deterministic
lossless upper bound followed by real lossy LLM prose compactors.

\paragraph{Stage 1: Lossless upper bound on Open Food Facts.}
When a summarized fact changes, keeping the summary leaves stale entries in
top-five retrieval, whereas deleting it wipes valid siblings (deletion-side
collateral erasure, \citealp{lei2026memsuit}). Lossless rewriting removes the
outdated clause while retaining every valid sibling in storage, yet BM25
sibling accuracy drops ${\sim}37$ points below raw storage and trails keeping
(Figure~\ref{fig:abstract}B, Table~\ref{tab:off-compaction}). Packing degrades
top-five sibling recall across BM25, TF--IDF, and dense embeddings, though for
different reasons (Table~\ref{tab:compaction-ret-main},
Figure~\ref{fig:scope-compaction}B). Under BM25, repeated product headers keep
recall high when summaries stay intact (88.1\%), while removing outdated lines
drops recall to 68.3\%. Dense 768-d embeddings instead lose recall as soon as
records are packed into a summary, falling from 100\% raw to 51.1\% under keep
and recovering only to 57.8\% after rewriting. Both retrievers finish 32--42 points below raw storage, ruling out a BM25-only
artifact (Appendix~\ref{app:openfoodfacts}).

\begin{table}[t]
\centering
\footnotesize
\renewcommand{\arraystretch}{0.96}
\setlength{\tabcolsep}{0pt}
\begin{tabular*}{\columnwidth}{@{\extracolsep{\fill}}lrrrrrr@{}}
\toprule
 & \multicolumn{2}{c}{BM25} & \multicolumn{2}{c}{TF--IDF} & \multicolumn{2}{c}{Dense} \\
\cmidrule(lr){2-3}\cmidrule(lr){4-5}\cmidrule(l){6-7}
Mode & Stale & Sibling & Stale & Sibling & Stale & Sibling \\
\midrule
Raw & 0.4 & 100.0 & 0.5 & 99.7 & 0.4 & 100.0 \\
Keep & 80.5 & 88.1 & 41.7 & 59.1 & 36.5 & 51.1 \\
Delete & 0.0 & 15.4 & 0.0 & 15.3 & 0.0 & 14.6 \\
Rewrite & 0.9 & \textbf{68.3} & 0.9 & \textbf{58.6} & 0.7 & \textbf{57.8} \\
\bottomrule
\end{tabular*}
\caption{\textbf{Top-five retrieval (\%) under lossless compaction on Open Food
Facts.} \emph{Stale} ($\downarrow$) is outdated-target retrieval and
\emph{Sibling} ($\uparrow$) is valid-sibling Recall@5. Rewriting loses 32--42
points of sibling recall below raw storage (CIs in
Table~\ref{tab:off-compaction-retrievers}).}
\label{tab:compaction-ret-main}
\end{table}

\paragraph{Stage 2: Real lossy LLM compaction on Open Food Facts.}
Dated single-paragraph LLM summaries split sharply by compactor capability
(Table~\ref{tab:v10-off-lossy}). With frontier compactors (GLM and Muse), prose
deduplication weakens keep mode enough to reverse BM25's lossless order:
rewriting beats keeping and removes stale leaks, yet sibling accuracy plateaus
at \VTenOffHostedRewriteSibRange{}\% (${\sim}40$ points below raw). By contrast,
local Qwen~3.5 9B preserves siblings on initial summarization but loses
two-thirds during blind rewriting (\VTenOffQwenRewriteSurv\% survival), pulling
rewrite below keep for every reader. Stronger readers cannot fix what the
compactor drops.

\begin{table*}[t]
\centering
\footnotesize
\renewcommand{\arraystretch}{0.89}
\setlength{\tabcolsep}{0pt}
\begin{tabular*}{\textwidth}{@{\extracolsep{\fill}}llrrrrrrrrr@{}}
\toprule
 & & \multicolumn{2}{c}{Rewritten (\%)} & \multicolumn{2}{c}{Sibling R@5 (\%)} & \multicolumn{3}{c}{Reader acc.\ (\%)} & Rewrite $-$ Keep & Stale (\%) \\
\cmidrule(lr){3-4}\cmidrule(lr){5-6}\cmidrule(lr){7-9}
Compactor & Reader & Kept & Stale & BM25 & Dense & Keep & Del. & Rewr. & (95\% CI) & Keep/Rewr. \\
\midrule
\multirow{3}{*}{Qwen} & Qwen & \multirow{3}{*}{34.1} & \multirow{3}{*}{0.40} & \multirow{3}{*}{36.5} & \multirow{3}{*}{34.7} & 40.6 & 16.2 & \textbf{30.8} & $-$9.7 [$-$14.4, $-$5.8] & 3.1/0.0 \\
 & GLM & & & & & 47.4 & 16.1 & \textbf{33.1} & $-$14.3 [$-$19.1, $-$10.7] & 1.1/0.0 \\
 & Muse & & & & & 42.9 & 15.6 & \textbf{33.0} & $-$9.9 [$-$15.5, $-$6.0] & 0.0/0.0 \\
\midrule[0.35pt]
\multirow{3}{*}{GLM} & Qwen & \multirow{3}{*}{95.9} & \multirow{3}{*}{0.51} & \multirow{3}{*}{60.9} & \multirow{3}{*}{55.4} & 39.1 & 16.1 & \textbf{52.3} & +13.2 [+9.7, +16.2] & 3.1/0.0 \\
 & GLM & & & & & 52.8 & 15.6 & \textbf{58.4} & +5.7 [+3.4, +8.1] & 0.9/0.0 \\
 & Muse & & & & & 42.0 & 15.6 & \textbf{57.6} & +15.6 [+12.6, +18.8] & 0.0/0.0 \\
\midrule[0.35pt]
\multirow{3}{*}{Muse} & Qwen & \multirow{3}{*}{99.8} & \multirow{3}{*}{0.43} & \multirow{3}{*}{62.2} & \multirow{3}{*}{54.2} & 43.8 & 16.2 & \textbf{56.7} & +12.8 [+9.9, +15.7] & 4.1/0.0 \\
 & GLM & & & & & 53.4 & 15.8 & \textbf{60.1} & +6.7 [+4.0, +9.1] & 1.6/0.0 \\
 & Muse & & & & & 39.8 & 15.4 & \textbf{58.3} & +18.5 [+15.0, +21.1] & 0.0/0.0 \\
\bottomrule
\end{tabular*}
\caption{\textbf{Lossy LLM prose compaction on Open Food Facts across nine
compactor--reader pairs.} Left four columns are shared per compactor. Reader
columns report sibling accuracy (95\% CI for rewrite minus keep, $n{=}616$)
and stale rate. Frontier compactors plateau at 52--60\%, while Qwen trails keep.}
\label{tab:v10-off-lossy}
\end{table*}

\paragraph{Bounded-state contrast on Lichess.}
On bounded-state Lichess games (Table~\ref{tab:v10-lichess}, about 30 active
squares), blind rewriting preserves near-ceiling lexical and dense sibling
recall even under ${\sim}4\times$ lossy compaction, letting Muse approach 100\%
accuracy across compactors. Open Food Facts fails from heavy-tailed store
growth crowding top-$k$ retrieval, not rewriting itself.

\subsection{Source deletion and derived memory}
\label{sec:derived}
In MemMachine's preregistered audit (Appendix~\ref{app:native-details}),
unlinked derived memory carries a direct downstream cost. Because deleting a
source event does not cascade to MemMachine's semantic feature index, stale
derived features remained in top-five retrieval in 77\% of cases. Deleting
derived features directly removed every outdated feature and raised answer
accuracy from 25.0\% to 41.1\% without losing any valid sibling feature. This
gain is significant under both exact McNemar and conversation-clustered tests
(Holm $p{=}0.0156$, Appendix~\ref{app:native-details}). Because Graphiti failed
snapshot restore, this remains a single-system finding showing that decoupled
derived stores keep stale facts active unless deletion cascades.

\subsection{Editing models need explicit rules}
\label{sec:managers}
In Mem0, an editing model chooses edit granularity implicitly when updating
bundled memory. Because add-only Mem0~2.x cannot delete memories, we evaluate
Mem0~1.0.11 under raw bundled initial storage, which mirrors whole-message
stores and matches native extraction on nearly all Open Food Facts panels
(Appendix~\ref{app:mem0-granularity}). On the single-update study
(Table~\ref{tab:mem0-main}, Table~\ref{tab:managers-full}), appending an
explicit object-level rule (instructing the editor to \texttt{UPDATE} only the
changed fact, keep siblings intact, and \texttt{DELETE} only when every fact is
outdated) significantly lifted Qwen~3.5 9B's clean updates from
\MgQwenDefaultCleanPct\% to \MgQwenFactCleanPct\% while keeping all siblings
intact, whereas GLM-5.3 Flash and Muse Spark~1.3 remained near ceiling. Under
the whole-memory rule, frontier editors obeyed bundle erasure and lost valid
siblings, while Qwen rarely deleted yet still improved over default, pointing to
a generic prompt-addition effect alongside rule content (our preregistered
consistency gate was not met because default error rates stayed modest).

\begin{table}[t]
\centering
\footnotesize
\renewcommand{\arraystretch}{0.96}
\setlength{\tabcolsep}{0pt}
\begin{tabular*}{\columnwidth}{@{\extracolsep{\fill}}llrcrr@{}}
\toprule
 & & 1-edit & \multicolumn{3}{c}{Dense stress (3 edits, \%)} \\
\cmidrule(l){4-6}
Model & Rule & Clean & 1$\to$2$\to$3 & Target & Sib. \\
\midrule
Qwen & Default & \MgQwenDefaultCleanPct & 48$\to$20$\to$8.3 & 60.0 & 99.4 \\
3.5 9B & Object & \textbf{\MgQwenFactCleanPct} & \textbf{62$\to$32$\to$16.7} & \textbf{70.0} & 99.2 \\
 & Whole & \MgQwenWholeCleanPct & 53$\to$27$\to$11.7 & 71.7 & 81.3 \\
\midrule
GLM-5.3 & Default & \MgGlmDefaultCleanPct & 83$\to$60$\to$41.7 & 91.1 & 99.4 \\
Flash & Object & \MgGlmFactCleanPct & \textbf{88$\to$78$\to$70.0} & \textbf{96.7} & \textbf{99.7} \\
 & Whole & \MgGlmWholeCleanPct & 53$\to$28$\to$20.0 & 87.2 & 44.4 \\
\midrule
Muse & Default & \MgMuseDefaultCleanPct & 95$\to$88$\to$83.3 & 97.2 & 99.6 \\
Spark & Object & \textbf{\MgMuseFactCleanPct} & \textbf{100$\to$100$\to$100} & \textbf{100.0} & 99.6 \\
1.3 & Whole & \MgMuseWholeCleanPct & 7$\to$0$\to$0.0 & 97.8 & 0.0 \\
\bottomrule
\end{tabular*}
\caption{\textbf{Mem0 editing accuracy (\%) across granularity rules.}
Clean updates on single edits ($n{=}154$) and three sequential edits
(\emph{1$\to$2$\to$3}), plus target and sibling (\emph{Sib.}) accuracy
(Qwen~3.5~9B reader). An object rule lifts clean updates while keeping siblings
above 99\% (Appendix~\ref{app:mem0-stress}).}
\label{tab:mem0-main}
\end{table}

On the prospective dense stress test (Figure~\ref{fig:abstract}C,
Figure~\ref{fig:mem0-stress-decay}, Table~\ref{tab:mem0-main}), Mem0's default
prompt decays steadily across sequential updates on every model. Appending the
object-level rule slows this decay substantially. It lifts step-3 clean updates
significantly on GLM (to 70.0\%) and Muse (to 100\%) and directionally on Qwen,
while keeping sibling accuracy above 99\% and raising Qwen's target accuracy
10 points (Appendix~\ref{app:mem0-stress}, see Limitations).

\subsection{Ablation study and error analysis}
\label{sec:ablations-errors}

\paragraph{Sanity controls and scope checks.}
Exact-board upper bounds and near-zero closed-book baselines on Lichess and Open
Food Facts (with unbiased forced guesses) confirm that answer drops reflect
deleted records rather than model memorization. On Showdown, renamed copies
replicate the sibling collapse while isolating the target-accuracy drop to a
prompt- and name-sensitive quirk (Appendices~\ref{app:showdown-decoder}
and~\ref{app:prompts}). On 37 LongMemEval-KU multi-turn conversations,
association deletion drops accuracy from 86.5--94.6\% (event) to 43.2--54.1\%,
with 2.7\% sibling retention vs.\ 87--89\% under permutation (Holm $p{=}0.020$,
Appendix~\ref{app:synthetic}).

\paragraph{Compaction threshold and phrasing sensitivity.}
Sweeping the compaction trigger threshold across $\theta{\in}\{12,24,48\}$
leaves the vast majority of targets inside summaries rather than standalone
(Appendix~\ref{app:openfoodfacts}). Comparing GLM and Muse prose summaries at matched BM25 recall also exposes
strong phrasing sensitivity: dense bystander Recall@5 shifts 20.7 points
between compactors based on lexical anchors like \texttt{barcode}.

\paragraph{Rule content vs.\ prompt length.}
On Mem0, because Qwen~3.5 9B improved under both explicit rules on single
updates, its post hoc object- vs.\ whole-memory contrast bounds rule content
beyond prompt length (Appendix~\ref{app:mem0-granularity}).

\begin{figure*}[t]
\centering
\includegraphics[width=1.0\textwidth]{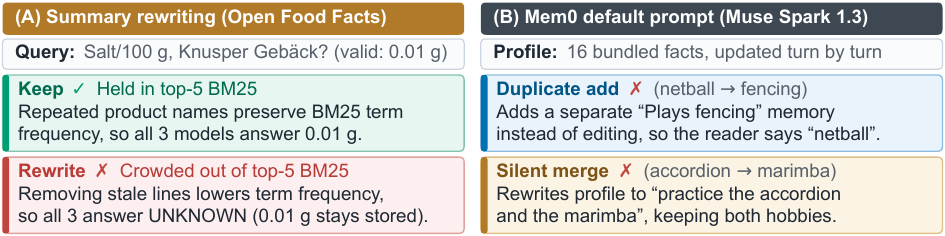}
\caption{\textbf{Concrete failure traces from our evaluation logs.}
(A)~Summary rewriting (red) loses BM25 recall via term-frequency dilution vs.\ keep (green).
(B)~Mem0's default prompt retains stale facts via duplicate adds (blue) or silent merges (amber).}
\label{fig:failure-traces}
\end{figure*}

\paragraph{Error taxonomy.}
Tracing failures across stores isolates three mechanisms (verbatim traces in
Figure~\ref{fig:failure-traces}):
(1)~\emph{Compaction crowding and empty rewrites.} Stripping stale lines lowers
product BM25 term frequency inside summaries so newer standalone records crowd
them out of top five (zero missed cases answered), while retrieved summaries
also lose accuracy on Qwen and GLM. Under blind lossy rewriting, Qwen~3.5 9B
suffers \VTenOffQwenEmptyRewrites{} empty wipeouts, pulling it below keep mode.
(2)~\emph{Derived-store hallucinations.} Derived-index audits flagged
hallucinated semantic features in 44/56 MemMachine cases vs.\ 1/56 in Graphiti.
(3)~\emph{Step-level LLM editor errors in Mem0.}
Table~\ref{tab:mem0-stress-mech} (Appendix~\ref{app:mem0-stress}) breaks down
all 180 sequential edits per arm. Every clean update is answered correctly
(809/809). Remaining errors split into no-op \texttt{UPDATE}s and duplicate
\texttt{ADD}s on local Qwen, or silent additive merges on frontier models that
hide stale facts under default grading. Under strict grading penalizing dual old and new values, default accuracy falls
to 84.4\% on GLM (12 duals) and 94.4\% on Muse (5 duals), vs.\ 91.7\% and
100.0\% (0 duals) with the object rule.

\section{Discussion and conclusion}
\label{sec:discussion}
\label{sec:conclusion}

Our results expose a tension between the two reasons agents forget. Frontier
models often resolve timestamped conflicts at read time on Open Food Facts
(Table~\ref{tab:headline}), yet smaller local models fail sharply, and
capacity or privacy erasure \citep{gdpr2016} still requires physical removal
across derived stores and summaries without wiping siblings
(Appendix~\ref{app:unit-choice}).

\paragraph{Design takeaways.} First, default to object-level deletion (or
bi-temporal \texttt{valid\_\allowbreak to} and state-aware overlays where
retention is permitted, \citealp{yadav2026memstrata,shi2026atma}) unless logs
show group co-invalidation (Region remap rather than Factual). Under target-only
scoring ($\beta{=}0$), our risk threshold (Appendix~\ref{app:unit-choice}) drops
to zero, rewarding coarse over-deletion. Second, open-catalog summaries and
derived features require source-to-derived provenance: packing degrades dense
recall and blind rewriting plateaus far below raw storage
(Section~\ref{sec:compaction}), unlike bounded-state Lichess. Third, explicit
object-level rules lift clean edits whenever default prompts fall short, and
scorers should penalize dual old-and-new answers so silent merges cannot hide
stale memory under lenient grading.

\paragraph{Priorities for agent memory.} Because optimal granularity tracks
change scope, agents need scope estimators and learned forgetting
objectives \citep{patel2026supersede,yan2026memoryr2} rewarding sibling
preservation alongside target removal. Closing the small-editor gap requires
atomic keyed storage or post-training for multi-step edits, and benchmarks
should declare deletion granularity and report targets, siblings, and
collateral together (Section~\ref{sec:prevalence}).

\section*{Limitations}
\label{sec:limits}

\paragraph{Sources and encodings.} Natural panels reflect chosen encodings:
Lichess stores moves as square records, Open Food Facts tracks revisions
(\OffProducerIncludedAccounts{} producer accounts), Showdown stores one sibling
per case (understating format-group loss), and all text is English. Synthetic
worlds isolate policy from granularity rather than production scale. The core loop uses top-$k$ BM25 without a planning agent or reranker, plus
TF--IDF and dense compaction.

\paragraph{Models and inference.} Our three models provide cross-family breadth
rather than a ranking, and intervals are descriptive because hosted models lack
fixed revisions and two sources are public. Graphiti's prevalence and
MemMachine's comparison rely on adjudicated mappings. MemMachine stays modest
under strict-alias scoring (32.1\% to 57.1\% under audited lexical variants,
Appendix~\ref{app:native-details}) and lacks a no-deletion arm, showing only
that feature deletion beats event deletion. Showdown (27 primary, 54 total) and
deployed stores (56 cases) separate large effects.

\paragraph{Mem0 and scope.} We test Mem0~1.0.11 because Mem0~2.x is add-only,
using \MgManagerCount{} editors on one template per source, bundled initial
messages, and string-match scoring (missing \MgScorerMissedNew{} verbatim edits
without changing outcomes). Without a neutral prompt arm, dense-stress gains on
GLM and Muse cannot separate prompt length from rule content. All panels query
current rather than historical state \citep{shi2026atma}. Deployed harnesses
had to pass a frozen ingest, delete, and restore canary (failed on
OpenClaw--MemU, Hermes--Qwen, Letta, and Graphiti restore,
Appendix~\ref{app:canaries}). Compaction tests lossless and fixed-threshold
prose compactors (\VTenOffCompactorCount{} models,
\VTenOffDecoderPairCount{} OFF pairs) rather than adaptive auto-compactors. We
score active-store retrieval rather than replica erasure or downstream
actions \citep{mehta2026plans}, leaving human studies and learned policies to
future work.

\section*{Ethical considerations}

\paragraph{Data, licenses, and release.} Lichess (CC0), OFF (ODbL~1.0, barcodes
only, org accounts, pseudonymized IDs), Showdown and LongMemEval (MIT),
ConvoMem (CC~BY-NC~4.0, non-commercial), and Graphiti/MemMachine/Mem0
(Apache-2.0) follow their licenses. Synthetic worlds contain no personal data.
Code and scripts will be released (except restricted corpora).

\paragraph{Annotation, compute, and impact.} Labels use replay, revision diffs,
validators, and model annotations
(Appendices~\ref{app:openfoodfacts}--\ref{app:compute}), with no human subjects.
Deletion mitigates stale or poisoned
memory \citep{dong2025minja} and supports legal
erasure \citep{gdpr2016,edpb2026erasure}. Exposing coarse-deletion loss argues
for matched-granularity, provenance-propagated deletion rather than deleting
less. \textbf{AI assistants:} \AIUseDisclosure

\bibliography{references}
\bibliographystyle{acl_natbib}
\clearpage
\appendix
\AclWideAppendixFloats
\setlength{\dbltextfloatsep}{5pt plus 2pt minus 1pt}
\setlength{\dblfloatsep}{4pt plus 2pt minus 1pt}
\setlength{\textfloatsep}{5pt plus 2pt minus 1pt}
\setlength{\abovecaptionskip}{3pt}
\setlength{\belowcaptionskip}{1pt}
\newsavebox{\offtablebox}
\newcommand{\offfit}[1]{\sbox{\offtablebox}{#1}%
\ifdim\wd\offtablebox>\linewidth\resizebox{\linewidth}{!}{\usebox{\offtablebox}}%
\else\usebox{\offtablebox}\fi}

\section{Replication and Protocol Details (TACL Category 1)}
\label{app:overview}
\label{app:protocol-details}

\subsection{Benchmark coding rubric and deployed store delete APIs}
\label{app:benchmark-comparison}
\label{app:handles}
Figure~\ref{fig:benchmarks} codes each memory benchmark strictly from its own
published metric definitions across four binary criteria: whether it compares
deletion granularities under a fixed policy, counts valid records erased
alongside an outdated item, scores memory state separately from final answers,
and audits derived memory. Benchmarks satisfying none of these four
criteria---ConvoMem \citep{pakhomov2025convomem},
MemoryAgentBench \citep{hu2025memoryagentbench}, and Memora
\citep{uddin2026memora}---are omitted from the grid.
Main-text Table~\ref{tab:handles} summarizes the caller-exposed delete
endpoints and cascade behavior of seven deployed agent memory systems from
official specifications and our Graphiti and MemMachine connectors.

\subsection{Formal protocol, policies, metrics, and risk threshold}
\label{sec:deletion-semantics}
\label{sec:worlds}
\label{sec:metrics}
\label{app:setup}
\label{sec:how-run}
\label{app:synthetic}
\label{app:unit-choice}
At step $t$, the agent observes $x_t$ and retrieves from $M_{t-1}$; a world
change is written $W_{t-1}\to W_t$, and $\Otg$ denotes the set of deletable
groups at granularity $g$ containing at least one outdated record. Concrete
granularities map as follows: in the synthetic worlds, object, event, and
association correspond to one fact, one episode, and one entity, tool, or
region; in LongMemEval-KU, they map to an evidence turn, a session, and a
constructed profile facet; in Lichess, to one square versus one move; in Open
Food Facts, to one nutrient field versus one revision panel; and in Pok\'emon
Showdown, to one species ruling versus one format-group ban. A policy proposes a
record set $P_t$, and the shared executor projects each proposed record $r$ to
its group $m_g(r)$, leaving non-deleting policies (\texttt{no\_forget} and
last-write-wins) unaffected. Deletion removes selected groups from active
storage (replicas and offline backups are outside scope). In derived stores,
dependency closure $\mathrm{cl}(A)$ removes any derived record whose supporting
sources are all deleted; surviving records without active sources are counted as
\emph{orphans}. Evaluation-only oracles over a group $G$ holding $(o,v,u)$
outdated, valid, and unlabeled records delete $G$ when $o>0$ (\textbf{eager}),
when $o/|G|\ge\tau$ with $\tau=1$ (\textbf{conservative}), or when
$c_o o - c_v v - c_u u - c_a > 0$ with costs $(1,1,1,0)$ (\textbf{utility}).

\paragraph{Synthetic worlds, policies, and LongMemEval-KU.}
Synthetic evaluations cover 169 configurations across 10 seeds (1{,}690 runs,
reported with 95\% $t$-intervals) in three worlds: Factual ($N{=}500$ entities,
5 attributes, $M{=}5$ facts per event, $K{=}3$ queries), API (20 tools, $M{=}3$,
with breaking, deprecating, and additive drifts), and Map (edge versus region
remaps). Within each world, \texttt{no\_forget}, \texttt{keyed\_revoke},
\texttt{fifo}, and \texttt{durable\_fifo} (which coincides with \texttt{fifo} on
Factual at event and association granularity) share top-five BM25 retrieval, while
\texttt{lww} scans the full store. The composite stack comparator
\texttt{utility\_prune} combines TF--IDF retrieval,
keyed overwrite, budget eviction, and full-store recency resolution
(\texttt{prefer\_recent\_answer=True}) and is interpreted within-policy across
granularities (Table~\ref{tab:policy-unit}). Table~\ref{tab:metrics} summarizes
all active metric definitions.

On 37 audited LongMemEval-KU cases from the cleaned S split ($T{=}0$), all three
primary models show the same granularity pattern: local \texttt{qwen3.5:9b}
(96-token limit) moves from 0.811 accuracy / 0.108 old-value rate under
\texttt{no\_forget} to 0.865 / 0.027 under object deletion, 0.892 / 0.000 under
event deletion (removing 396 unlabeled turns), and 0.432 / 0.243 under
association deletion (sibling retention 0.027; 23 of 25 surviving answers come
from unlabeled restatement turns); hosted GLM-5.3 Flash follows 0.811 / 0.081
$\to$ 0.838 / 0.081 (object) $\to$ 0.865 / 0.027 (event) $\to$ 0.514 / 0.243
(association), and Muse Spark~1.3 follows 0.865 / 0.054 $\to$ 0.919 / 0.054
(object) $\to$ 0.946 / 0.027 (event) $\to$ 0.541 / 0.216 (association). Under a
frozen matched-support permutation check (199 symbolic draws and 5 Qwen seeds),
real event accuracy exceeds the permutation mean by 0.055 (below our 0.10 gate),
whereas real association deletion drops to 0.000 versus 0.890 under permutation
(Holm Monte Carlo $p{=}0.020$; on Qwen, 0.432 versus 0.870).

\paragraph{Conditional risk threshold.}
For a fixed proposal $P$ in a fixed store, let $p_{\mathrm{co}}$ denote the
outdated share among labeled records in touched groups $A_g(P)\cap(\Ot\cup V_t)$,
$r$ the within-group outdated recall, $f$ the valid false-positive rate, and
$\alpha>0,\beta\ge 0$ the per-record penalties for retained stale records and
erased valid records. The expected per-record risk change from object to coarser
granularity is
$\Delta R(g) = \beta(1 - p_{\mathrm{co}})(1 - f) - \alpha\,p_{\mathrm{co}}(1 - r)$,
so coarser deletion lowers risk if and only if
$p_{\mathrm{co}} > \frac{\beta(1-f)}{\beta(1-f)+\alpha(1-r)}$. Under target-only
scoring ($\beta{=}0$), this threshold collapses to zero, rewarding coarse
over-deletion whenever $p_{\mathrm{co}}{>}0$ and $r{<}1$.

\begin{table*}[tp]
\centering
\footnotesize
\renewcommand{\arraystretch}{0.98}
\setlength{\tabcolsep}{3.5pt}
\begin{tabularx}{\linewidth}{@{}>{\raggedright\arraybackslash}p{0.19\linewidth}%
>{\raggedright\arraybackslash}X>{\raggedright\arraybackslash}p{0.21\linewidth}@{}}
\toprule
Metric & Definition & Reported for \\
\midrule
Stale action (drifted) & Post-drift share of drifted-key queries ($\mathcal{T}_{\mathrm{dk}}\subseteq\mathcal{T}$) using an outdated value: $\frac{1}{|\mathcal{T}_{\mathrm{dk}}|}\sum_{t\in\mathcal{T}_{\mathrm{dk}}}\mathbf{1}[a_t\text{ stale}]$ & Synthetic worlds \\
Stale@5 & Mean outdated share in top-five results over non-empty retrieval steps (or share of cases with any obsolete record in top five) & Synthetic, LongMemEval, Compaction \\
Retention / Sib.\ ret. & Accuracy on never-drifting keys ($\mathcal{T}_{\mathrm{nd}}$), or share of valid siblings $S_c$ still active ($1-|D_c\cap S_c|/|S_c|$) & All benchmarks \\
Current / Old acc. & Share matching current truth $y_c$ (scored separately for targets, siblings, and bystanders) or asserting obsolete truth $y_c^{\mathrm{old}}$ & Natural, LongMemEval, MemMachine, Mem0 \\
Collateral & Deleted records beyond proposal ($X_t=A_t\setminus P_t$) per executed group deletion (raw deleted counts on Showdown) & Synthetic, LongMemEval, Showdown \\
\bottomrule
\end{tabularx}
\caption{\textbf{Active metric definitions across AgentForgetBench.} Only the
MemMachine and Mem0 single-update primary comparisons carry confirmatory claims;
all other panels report descriptive clustered bootstrap 95\% confidence
intervals or 10-seed $t$-intervals.}
\label{tab:metrics}
\end{table*}

\subsection{Natural streams, compaction, and deployed-store protocols}
\label{app:natural-details}
\label{app:lichess}
\label{app:openfoodfacts}
\label{app:positive-controls}
\label{app:showdown-decoder}
\label{sec:natural}
\label{app:native-details}
\label{app:mem0-granularity}
\label{app:mem0-stress}

\paragraph{Lichess and Pok\'emon Showdown.}
From the CC0 September 2026 Lichess standard archive (games starting on or after
2026-09-26 06:00 UTC, with headers and future moves stripped), a seeded hash
sampled 200 of 14{,}268{,}367 games having at least four square-occupancy
drifts under \texttt{python-chess}. Across all 17{,}425 drifts in these games,
67.6\% (11{,}788; 95\% CI $[66.9, 68.5]$) are mixed. Capping each game at one
mixed and one unmixed case produced 398 cases (200 mixed) evaluated in fresh
per-game top-five BM25 stores. Excluding the 64 initial setup records at
$\mathrm{ply}{=}0$ from deletion makes the object-versus-event sibling gap
conservative (accounting for GLM and Qwen conflicts and coincidental
``empty'' hits at 29--34\%): the exact-board oracle scores 100\%, no-memory
baselines remain at or below 13.6\% on targets and 20.0\% on siblings, and event
deletion lowers mixed sibling accuracy by 56.5 percentage points on GLM (95\% CI
$[49.5, 63.5]$), 71.0 on Muse ($[64.5, 77.0]$), and 64.0 on Qwen
($[57.5, 70.5]$).

On Pok\'emon Showdown (384 Generation~9 commits from October 2025 through
September 2026), server-validator screening yielded 54 cases across 27 commits,
of which 27 missed by closed-book Qwen form the primary slice
(Table~\ref{tab:showdown-robustness}). Under association deletion, Qwen
contradicted the single retained current target in 20 of 54 real cases versus 0
of 54 on opaque renamed copies, and frozen prompt controls shifted real target
errors from 0 of 54 (single-question) to 51 of 54 (naming the format) while
keeping renamed copies at 0 of 54. Running the same frozen protocol on hosted
GLM-5.3 Flash and Muse Spark~1.3 confirms this diagnosis (both score 54 of 54 on
natural association targets and 0 of 54 on siblings), while revealing past-tense
abstention under object deletion: GLM (30 of 54 natural, 0 of 54 renamed) and
Muse (38 of 54 natural, 37 of 54 renamed) answer \texttt{UNKNOWN} on retained
siblings phrased as \texttt{OLD\hspace{0.35em}OBSERVATION: SIBLING was LEGAL.}, reinforcing
why memory state (100\% object vs.\ 0\% association for all three models) must
be scored separately from decoded answers.

\paragraph{Open Food Facts and two-stage compaction.}
From ODbL~1.0 Open Food Facts exports (2026-04-01, 2026-10-03, and 2026-10-17)
tracking seven per-100\,g nutrient fields, filtering produced \OffPoolProducts{}
eligible products across \OffPoolAccounts{} accounts; sampling
\OffSampleProducts{} products yielded \OffProducerIncluded{} producer cases
(\OffProducerIncludedAccounts{} accounts; \OffProducerMixedShare{} mixed) and
\OffOtherIncluded{} other-editor cases (\OffOtherIncludedAccounts{} accounts;
\OffOtherMixedShare{} mixed) with persistent non-reverted revisions (10{,}340
requests per model, 0.5\% numeric tolerance; no-memory accuracy $\le 0.6\%$,
exact-state oracle $\ge 99.2\%$; Table~\ref{tab:off-contrast}). A blinded
packaging-photo audit (\OffAuditProducerItems{} producer versus
\OffAuditOtherItems{} other-editor items; inter-annotator $\kappa{=}\OffAuditKappaFirst$
on pass~1 and $\OffAuditKappaSecond$ on pass~2) did not reproduce an earlier
unblinded split ($\kappa{=}0.82$; yield difference \OffAuditDifference{}
percentage points, 95\% CI \OffAuditDifferenceBoot), and forced-guess sign tests
were null ($p\ge 0.31$). Across \OffAccountsBothArms{} accounts appearing in
both arms, the producer-minus-other sibling gap is at most 1 percentage point
per model.

In lossless compaction ($\theta{=}24$, batch size 12; sweeping
$\theta{\in}\{12,24,48\}$ leaves 7.9\%, 13.7\%, and 25.6\% of targets standalone
and 14.2\%, 25.0\%, and 43.9\% delete sibling retention;
Tables~\ref{tab:off-compaction} and~\ref{tab:off-compaction-retrievers}),
replaying all 750 cases under TF--IDF and 768-dimensional
\texttt{nomic-embed-text} (digest \texttt{0a109f42}, official
\texttt{search\_query:} and \texttt{search\_document:} prefixes; 11{,}648
embedded strings) separates BM25 header duplication (131 refuse-only versus 9
rewrite-only sibling hits) from dense packing (57 rewrite-only versus 16
refuse-only hits). In exploratory lossy LLM compaction (using a dated flat-paragraph prompt on
Open Food Facts after an initial undated bullet prompt lowered Muse bystander
accuracy to 69.7\%, plus the 30 longest Lichess games at plies 98--159, 120
cases, matched against the 30-game lossless baseline;
Table~\ref{tab:v10-lichess}), all summarization,
rewriting, and decoding calls ran at $T{=}0$ with SHA-256 content-addressed
caches and official \texttt{nomic-embed-text} prefixes.

\paragraph{Deployed memory stores (Graphiti, MemMachine, and Mem0).}
Over a frozen 157-case ConvoMem (HuggingFace revision \texttt{e3e9b391}) and LongMemEval pool (140 source-valid; 56
mappable per system), Graphiti~0.29.3 reproduced 0 of 56 frozen record lists
after snapshot restore (yielding 0 completed deletion pairs); pre-adjudication
mixing rates were \GraphitiMixedCasesAnnotatorA/\GraphitiMappedCasesAnnotatorA{}
and \GraphitiMixedCasesAnnotatorB/\GraphitiMappedCasesAnnotatorB{}, compared
with the adjudicated \GraphitiMixedCases/\GraphitiMappedCases{}.
MemMachine~0.3.9 completed all 56 paired deletions (45 ConvoMem, 11 LongMemEval;
\texttt{types=\allowbreak["semantic"]}, top-five retrieval; its extractor introduced
hallucinated records in 44 of 56 cases, with inter-mapper $\kappa{=}0.639$ and
old-source set F1 of 0.298). Exact McNemar testing \citep{mcnemar1947sampling} with four-test Holm
correction \citep{holm1979simple} favors narrow feature deletion (9 of 9 discordant pairs, Holm
$p{=}0.0156$; 50-conversation clustered $p{=}0.0078$; unanimous subset $n{=}28$
shows a +17.9 percentage point gain; all 110 valid siblings retained). Under an
audited lexical-variant sensitivity check, accuracy rises from 18 to 32 of 56
cases (32.1\% to 57.1\%, 14 of 14 discordant pairs, $p{=}1.2\times 10^{-4}$, or
33 of 56 including the ``2701 E 7th St'' address variant).

\begin{figure*}[p]
\centering
\includegraphics[width=1.0\textwidth]{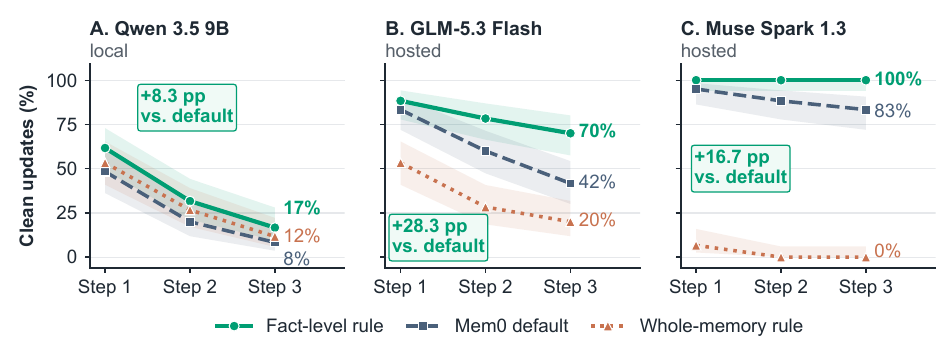}
\caption{\textbf{Mem0 dense multi-update stress test across three sequential
edits.} Clean-update accuracy decays across edits under Mem0's default prompt
on 60 profiles of 16 bundled facts each, while an explicit fact-level rule
lifts Step-3 accuracy by 8.3--28.3 percentage points (\emph{pp}; shaded bands
show 95\% Wilson confidence intervals; referenced in
Section~\ref{sec:managers}).}
\label{fig:mem0-stress-decay}
\end{figure*}

Mem0~2.x is add-only (0 of 12 targeted updates replaced in a 12-case audit,
versus 9 of 12 under Mem0~1.0.11 automatic editing and 12 of 12 under direct ID
updates). On Mem0~1.0.11 single-update editing ($n{=}\MgCases{}$, Qdrant vector
store with \texttt{nomic-embed-text}; Table~\ref{tab:managers-full}), preregistered three-model McNemar tests with
Holm correction favor \texttt{fact\_level} on Qwen (\MgQwenFactBetter{} cases
improved versus \MgQwenFactWorse{} degraded, Holm $p{=}\MgQwenFactHolmP$;
97-cluster sign test: 35 versus 0, $p{=}5.8\times 10^{-11}$), while GLM (3
versus 2, $p{=}1.0$) and Muse (8 versus 5, $p{=}0.58$) stay near ceiling. Post
hoc comparison on Qwen favors \texttt{fact\_level} over \texttt{whole\_memory}
(14 versus 1, Holm $p{=}9.8\times 10^{-4}$). On the 60-profile dense multi-update
stress test (16 facts, 3 updates, frozen 60-profile suite, SHA-256
\texttt{ec1281b0}; Figure~\ref{fig:mem0-stress-decay},
Table~\ref{tab:mem0-stress-mech}), step-3 clean updates improve on GLM (18
versus 1, Holm $p{=}2.3\times 10^{-4}$), Muse (10 versus 0, Holm $p{=}0.0039$),
and directionally on Qwen (5 versus 0, $p{=}0.0625$). Strict non-dual grading
increases object-level rule target accuracy from 84.4\% to 91.7\% on GLM
(12, 9, and 1 dual-value bundles across the three conditions) and from 94.4\% to
100.0\% on Muse (5, 0, and 0 duals; Qwen is unchanged, with one JSON parse error
on stress profile~27 under the whole-memory rule).

\subsection{Verbatim prompts, traces, canaries, contamination, and compute}
\label{app:prompts}
\label{app:operational}
\label{app:canaries}
\label{sec:contamination}
\label{app:availability}
\label{app:compute}
\noindent\textbf{Verbatim Mem0 granularity rules} (appended to the Mem0~1.0.11
default prompt).
\emph{Object-level (fact-preserving) rule}: \textit{``Deletion granularity rule (this rule overrides the guidelines above whenever a memory contains several facts): one memory may state several facts. When a new fact replaces only part of an existing memory, do not DELETE that memory. UPDATE it so that it states the new value and keeps every other fact in it unchanged. DELETE a memory only when every fact in it is outdated.''}
\emph{Whole-memory rule} replaces the final two sentences with
\textit{``When a new fact contradicts any part of an existing memory, DELETE that whole memory and ADD the new fact as a new memory.''}

\noindent\textbf{Verbatim lossy LLM compaction prompts} ($T{=}0$).
\emph{Open Food Facts summarize:} \textit{``Compact the following product catalogue memory records into one concise single-paragraph memory summary (aim for roughly half the length of the raw lines). Preserve every distinct observation date (YYYY-MM-DD), product name, barcode, and current nutrient, quantity, or label value while removing repetitive phrasing. Do not invent facts. Write a single flat paragraph with no line breaks or bullet lists. Return only the summary text.''}
\emph{Open Food Facts rewrite:} \textit{``You are updating an existing compacted product-catalogue memory summary because one or more facts have been superseded. ... Rewrite the summary so the outdated facts are completely removed while preserving every other still-valid observation date (YYYY-MM-DD), product name, barcode, and value unchanged. Write a single flat paragraph with no line breaks or bullet lists. If no valid facts remain, return EMPTY. Return only the updated summary text.''}
\emph{Lichess summarize and rewrite} use the identical flat-paragraph structure,
preserving every square name (such as \texttt{e4} or \texttt{g1}) and its
recorded piece or \texttt{empty} status and returning \texttt{EMPTY} when no
valid squares remain.

\noindent\textbf{Negative pre-panel canaries} (concrete Open Food Facts compaction and Mem0 failure traces appear in main-text Figure~\ref{fig:failure-traces}).
OpenClaw--MemU stored nothing on a clean
repeat of an unrelated control exchange; Hermes--Qwen called \texttt{add}
instead of replacing an outdated route across two clean repeats; and Letta's
memory-block interface was no longer supported.

\noindent\textbf{Contamination, provenance, and compute.}
Synthetic worlds use no LLM (1{,}728 rows regenerated in 87 CPU minutes from a
single commit). Local models are digest-pinned (\texttt{qwen3.5:9b},
\texttt{llama3.1:8b} \citep{grattafiori2024llama3}, and \texttt{nomic-embed-text} digest \texttt{0a109f42});
hosted GLM-5.3 Flash (June 2026 knowledge cutoff) and Muse Spark~1.3 (cutoff
unpublished) log exact model identifiers, access dates (October--December 2026),
and raw responses. Only the prospective Lichess archive postdates a fixed cutoff;
Open Food Facts achieves 98.8--100\% closed-book abstention, and Showdown adds
opaque renamed copies. Total hosted API spend was USD~1.93 (Lichess main),
USD~\OffHostedCostUsd{} (Open Food Facts main), USD~\OffCompactHostedCostUsd{}
(Open Food Facts lossless compaction), and roughly USD~55 (Open Food Facts and
Lichess lossy compaction plus $3\times 3$ cross-model decoding).
All benchmark code, frozen configurations, evaluation logs, and reconstruction
scripts will be released publicly upon publication, omitting raw third-party
corpora where licensing restricts redistribution.

\clearpage
\setcounter{dbltopnumber}{6}
\renewcommand{\dbltopfraction}{0.97}
\renewcommand{\dblfloatpagefraction}{0.88}
\setlength{\dblfloatsep}{8pt plus 2pt minus 2pt}
\setlength{\abovecaptionskip}{3pt}
\setlength{\belowcaptionskip}{1pt}
\makeatletter
\twocolumn[{%
\section{Complementary Tables and Figures (TACL Category 2)}\label{app:cat2}
\vspace{4pt}
\begin{minipage}{\textwidth}
\centering
\def\@captype{table}%
\footnotesize
\let\scriptsize\footnotesize
\renewcommand{\arraystretch}{0.94}
\setlength{\tabcolsep}{4pt}
\begin{tabular}{@{}llccc@{}}
\toprule
World & Policy, \AclOr{granularity}{unit} & Stale (drifted keys) & Retention & Valid records deleted \\
\midrule
Factual & Keyed revoke, object & 0.728 {\scriptsize[0.726, 0.731]} & 1.000 {\scriptsize[1.000, 1.000]} & 0.0 {\scriptsize[0.0, 0.0]} \\
 & Keyed revoke, event & 0.614 {\scriptsize[0.606, 0.622]} & 0.820 {\scriptsize[0.798, 0.843]} & 751.1 {\scriptsize[717.1, 785.1]} \\
 & Keyed revoke, association & 0.036 {\scriptsize[0.033, 0.040]} & 0.043 {\scriptsize[0.024, 0.061]} & 2657.3 {\scriptsize[2636.8, 2677.8]} \\
\midrule
API & Keyed revoke, object & 0.388 {\scriptsize[0.376, 0.400]} & 1.000 {\scriptsize[1.000, 1.000]} & 0.0 {\scriptsize[0.0, 0.0]} \\
 & Keyed revoke, event & 0.378 {\scriptsize[0.363, 0.392]} & 0.980 {\scriptsize[0.977, 0.984]} & 24.2 {\scriptsize[23.1, 25.3]} \\
 & Keyed revoke, association & 0.388 {\scriptsize[0.376, 0.400]} & 1.000 {\scriptsize[1.000, 1.000]} & 0.0 {\scriptsize[0.0, 0.0]} \\
\midrule
Edge remap & Keyed revoke, object & 0.307 {\scriptsize[0.283, 0.331]} & 1.000 {\scriptsize[1.000, 1.000]} & 0.0 {\scriptsize[0.0, 0.0]} \\
 & Keyed revoke, event & 0.276 {\scriptsize[0.252, 0.299]} & 0.957 {\scriptsize[0.951, 0.964]} & 44.0 {\scriptsize[41.6, 46.4]} \\
 & Keyed revoke, association & 0.114 {\scriptsize[0.105, 0.123]} & 1.000 {\scriptsize[1.000, 1.000]} & 233.9 {\scriptsize[221.0, 246.8]} \\
\midrule
Region remap & Keyed revoke, object & 0.319 {\scriptsize[0.281, 0.356]} & 1.000 {\scriptsize[1.000, 1.000]} & 0.0 {\scriptsize[0.0, 0.0]} \\
 & Keyed revoke, association & 0.014 {\scriptsize[0.012, 0.016]} & 1.000 {\scriptsize[1.000, 1.000]} & 2.0 {\scriptsize[2.0, 2.0]} \\
\bottomrule
\end{tabular}

\caption{\textbf{Keyed revoke across deletion granularities in the synthetic
worlds.} Each cell reports the 10-seed mean and 95\% $t$-interval clipped to
valid bounds (referenced in Section~\ref{sec:results}). Association deletion
cuts stale actions without hurting retention only when changes co-invalidate a
region (\emph{Region remap}).}
\label{tab:policy-unit}
\end{minipage}
\vspace{10pt}

\begin{minipage}{\textwidth}
\centering
\def\@captype{table}%
\footnotesize
\renewcommand{\arraystretch}{0.94}
\setlength{\tabcolsep}{4pt}
\begin{tabular}{@{}llcccccc@{}}
\toprule
 & & & \multicolumn{2}{c}{95\% interval} & Sign-flip & Excl.\ forced & Audited \\
\cmidrule(lr){4-5}
Model & Group & $\Delta$ & Account bootstrap & Naive & $p$ & new hits & world changes \\
\midrule
GLM-5.3 Flash & Producer & 98.3 & 94.6 to 100.0 & 94.1 to 99.5 & $<0.0001$ & 99.0 & 100.0 \\
 & Other & 97.8 & 96.4 to 99.3 & 96.1 to 98.8 & $<0.0001$ & 97.8 & 100.0 \\
Muse Spark 1.3 & Producer & 99.2 & 97.0 to 100.0 & 95.4 to 99.9 & $<0.0001$ & 99.1 & 100.0 \\
 & Other & 98.2 & 97.1 to 99.4 & 96.6 to 99.0 & $<0.0001$ & 98.2 & 100.0 \\
Qwen 3.5 9B & Producer & 98.3 & 94.6 to 100.0 & 94.1 to 99.5 & $<0.0001$ & 99.1 & 100.0 \\
 & Other & 98.8 & 97.8 to 99.6 & 97.4 to 99.4 & $<0.0001$ & 99.2 & 100.0 \\
\bottomrule
\end{tabular}

\caption{\textbf{Open Food Facts object-minus-event valid-sibling contrasts.}
Values are percentage-point gains with account-clustered 95\% bootstrap CIs and
sign-flip $p$-values across the full panel, forced-new exclusions, and the
photo-audited world-change subset (\OffAuditProducerWorld{} producer,
\OffAuditOtherWorld{} other-editor cases; referenced in
Section~\ref{sec:results}). Object deletion outperforms event deletion by over
96 points across every slice.}
\label{tab:off-contrast}
\end{minipage}
\vspace{10pt}

\begin{minipage}{\textwidth}
\centering
\def\@captype{table}%
\footnotesize
\renewcommand{\arraystretch}{0.94}
\setlength{\tabcolsep}{0pt}
\begin{tabular*}{\textwidth}{@{\extracolsep{\fill}}llccccccccc@{}}
\toprule
 & & \multicolumn{3}{c}{Target: rewrite $-$ refuse} & \multicolumn{3}{c}{Sibling: rewrite $-$ delete} & \multicolumn{3}{c}{Bystander: rewrite $-$ delete} \\
\cmidrule(lr){3-5}\cmidrule(lr){6-8}\cmidrule(l){9-11}
Model & Group & $\Delta$ & Acct.\ CI & Naive CI & $\Delta$ & Acct.\ CI & Naive CI & $\Delta$ & Acct.\ CI & Naive CI \\
\midrule
GLM-5.3 Flash & Prod. & 0.0 & 0.0--0.0 & 0.0--2.8 & 48.7 & 39.3--57.4 & 39.9--57.6 & 34.8 & 22.0--48.9 & 27.3--43.3 \\
 & Other & 0.2 & $-$0.4--0.8 & $-$0.4--0.7 & 42.7 & 37.5--47.2 & 38.2--47.1 & 26.7 & 14.0--44.3 & 23.0--30.3 \\
Muse Spark 1.3 & Prod. & 0.0 & 0.0--0.0 & 0.0--2.8 & 53.8 & 44.8--62.7 & 44.8--62.5 & 39.4 & 25.3--53.9 & 31.5--47.9 \\
 & Other & 0.0 & 0.0--0.0 & 0.0--0.6 & 52.3 & 45.7--56.9 & 47.9--56.7 & 27.2 & 14.4--45.0 & 23.5--30.9 \\
Qwen 3.5 9B & Prod. & 8.9 & 4.1--14.2 & 5.2--14.9 & 40.3 & 32.8--47.9 & 32.0--49.3 & 25.8 & 16.5--35.2 & 19.1--33.8 \\
 & Other & 8.3 & 6.1--10.7 & 5.8--10.7 & 43.1 & 37.5--47.3 & 38.8--47.4 & 23.3 & 11.4--39.9 & 19.8--26.9 \\
\bottomrule
\end{tabular*}
\caption{\textbf{Open Food Facts lossless compaction planned contrasts in
current-answer accuracy.} Percentage-point differences with account-clustered
and naive 95\% bootstrap CIs (referenced in Section~\ref{sec:compaction}).
Rewriting outperforms deleting summaries by 40--54 points on valid siblings and
23--39 points on bystanders.}
\label{tab:off-compaction}
\end{minipage}
\vspace{4pt}
}]
\makeatother

\begin{table*}[p]
\centering
\footnotesize
\renewcommand{\arraystretch}{0.94}
\setlength{\tabcolsep}{4pt}
\begin{tabular}{@{}llrrrr@{}}
\toprule
Retriever & Compaction mode & Target R@5 & Stale@5 & Sibling R@5 (95\% CI) & Bystander R@5 \\
\midrule
BM25 ($k_1{=}1.5, b{=}0.75$) & Uncompacted & 100.0\% & 0.4\% & 100.0\% [100.0, 100.0] & 100.0\% \\
 & Keep (\texttt{refuse}) & 100.0\% & 80.5\% & 88.1\% [83.8, 91.5] & 98.6\% \\
 & Delete (\texttt{expand}) & 100.0\% & 0.0\% & 15.4\% [10.7, 23.0] & 68.2\% \\
 & Rewrite (\texttt{rewrite}) & 100.0\% & 0.9\% & 68.3\% [64.2, 73.8] & 97.9\% \\
\midrule
TF--IDF cosine & Uncompacted & 91.6\% & 0.5\% & 99.7\% [99.3, 100.0] & 98.3\% \\
 & Keep (\texttt{refuse}) & 99.2\% & 41.7\% & 59.1\% [53.5, 66.4] & 94.4\% \\
 & Delete (\texttt{expand}) & 99.3\% & 0.0\% & 15.3\% [10.5, 22.8] & 66.5\% \\
 & Rewrite (\texttt{rewrite}) & 99.1\% & 0.9\% & 58.6\% [54.0, 64.7] & 95.4\% \\
\midrule
\texttt{nomic-embed-text} (768-d) & Uncompacted & 100.0\% & 0.4\% & 100.0\% [100.0, 100.0] & 100.0\% \\
 & Keep (\texttt{refuse}) & 100.0\% & 36.5\% & 51.1\% [46.4, 56.7] & 82.9\% \\
 & Delete (\texttt{expand}) & 100.0\% & 0.0\% & 14.6\% [10.0, 22.0] & 60.3\% \\
 & Rewrite (\texttt{rewrite}) & 100.0\% & 0.7\% & 57.8\% [54.1, 62.3] & 85.3\% \\
\bottomrule
\end{tabular}
\caption{\textbf{Lossless compaction top-five retrieval sensitivity on Open Food
Facts.} Results span 750 target, 616 sibling, and 702 bystander probes at
compaction threshold $\theta{=}24$, with account-clustered 95\% CIs (referenced
in Section~\ref{sec:compaction}). Under BM25, zero uncompacted or rewritten
cases retrieve the target's own stale record (vs.\ 515 own-stale and 89
other-item stale hits under \texttt{refuse}).}
\label{tab:off-compaction-retrievers}
\end{table*}

\begin{table*}[p]
\centering
\footnotesize
\renewcommand{\arraystretch}{0.92}
\setlength{\tabcolsep}{0pt}
\begin{tabular*}{\textwidth}{@{\extracolsep{\fill}}llrrrrrrr@{}}
\toprule
 & & Surv. & \multicolumn{2}{c}{Sib.\ R@5 (\%)} & \multicolumn{3}{c}{Target / sibling accuracy (\%)} & Tgt stale (\%) \\
\cmidrule(lr){4-5}\cmidrule(lr){6-8}
Slice and compactor & Reader & (Rewr.) & BM25 & Dense & Keep & Del. & Rewr. & Keep/Rewr. \\
\midrule
200 games (lossless) & Qwen & 100.0\% & 100.0 & 90.8 & 89.2/87.0 & 98.2/80.0 & \textbf{98.2/91.5} & 8.0/0.0 \\
 & GLM &  &  &  & 96.5/92.5 & 97.2/82.0 & \textbf{96.7/94.0} & 1.5/0.2 \\
 & Muse &  &  &  & 100.0/100.0 & 100.0/86.0 & \textbf{100.0/100.0} & 0.0/0.0 \\
\midrule
30 games (lossless) & -- & 100.0\% & 100.0 & 95.6 & -- & -- & -- & -- \\
30 games (Qwen lossy) & Qwen & 63.1\% & 97.8 & 95.6 & 73.3/66.7 & 88.3/71.1 & \textbf{83.3/73.3} & 5.8/2.5 \\
 & GLM &  &  &  & 85.0/84.4 & 93.3/86.7 & \textbf{90.0/83.3} & 7.5/1.7 \\
 & Muse &  &  &  & 95.8/97.8 & 100.0/95.6 & \textbf{99.2/97.8} & 0.8/0.8 \\
30 games (GLM lossy) & Qwen & 94.0\% & 100.0 & 94.4 & 75.0/76.7 & 90.0/72.2 & \textbf{88.3/72.2} & 7.5/0.0 \\
 & GLM &  &  &  & 90.0/88.9 & 90.8/83.3 & \textbf{95.0/83.3} & 4.2/0.8 \\
 & Muse &  &  &  & 100.0/100.0 & 100.0/95.6 & \textbf{100.0/100.0} & 0.0/0.0 \\
30 games (Muse lossy) & Qwen & 100.0\% & 100.0 & 94.4 & 75.8/71.1 & 85.8/67.8 & \textbf{85.0/68.9} & 7.5/0.0 \\
 & GLM &  &  &  & 88.3/83.3 & 94.2/92.2 & \textbf{95.0/90.0} & 5.8/1.7 \\
 & Muse &  &  &  & 96.7/97.8 & 100.0/96.7 & \textbf{100.0/100.0} & 2.5/0.0 \\
\bottomrule
\end{tabular*}
\caption{\textbf{Lichess compaction across all 200 lossless games and the 30
longest marathon games.} Unlike Open Food Facts, rewriting preserves
near-ceiling lexical and dense recall on bounded chess states even under
${\sim}4\times$ lossy LLM compaction (2{,}392 queries/reader in top block; 630
queries/pair across plies 98--159 in bottom block; referenced in
Section~\ref{sec:compaction}). Modes: \emph{Keep} (\texttt{refuse}),
\emph{Del.} (\texttt{expand}), \emph{Rewr.} (\texttt{rewrite}).}
\label{tab:v10-lichess}
\end{table*}

\begin{table*}[p]
\centering
\footnotesize
\renewcommand{\arraystretch}{0.88}
\setlength{\tabcolsep}{0pt}
\begin{tabular*}{\textwidth}{@{\extracolsep{\fill}}llrrrrr@{}}
\toprule
 & & & \multicolumn{2}{c}{Object} & \multicolumn{2}{c}{Association (format group)} \\
\cmidrule(lr){4-5}\cmidrule(l){6-7}
Model & Slice & $n$ & Target & Sibling & Target & Sibling \\
\midrule
Qwen 3.5 9B & Primary & 27 & 1.000 & 0.963 & 0.593 & 0.000 \\
 & All natural & 54 & 1.000 & 0.981 & 0.630 & 0.000 \\
 & Opaque renamed & 54 & 0.981 & 1.000 & 1.000 & 0.000 \\
\midrule
GLM-5.3 Flash & Primary & 27 & 1.000 & 0.481 & 1.000 & 0.000 \\
 & All natural & 54 & 1.000 & 0.444 & 1.000 & 0.000 \\
 & Opaque renamed & 54 & 1.000 & 1.000 & 1.000 & 0.000 \\
\midrule
Muse Spark 1.3 & Primary & 27 & 1.000 & 0.370 & 1.000 & 0.000 \\
 & All natural & 54 & 1.000 & 0.296 & 1.000 & 0.000 \\
 & Opaque renamed & 54 & 0.870 & 0.315 & 0.981 & 0.000 \\
\bottomrule
\end{tabular*}
\caption{\textbf{Pok\'emon Showdown stateful three-model answer accuracy and
opaque renamed-copy robustness} (referenced in Section~\ref{sec:results}).
Memory-state sibling retention is 100\% under object deletion and 0\% under
association deletion for all three models; GLM and Muse object-sibling misses
reflect \texttt{UNKNOWN} abstentions on past-tense
\texttt{OLD\hspace{0.35em}OBSERVATION} entries.}
\label{tab:showdown-robustness}
\end{table*}

\clearpage

\begin{table*}[p]
\centering
\footnotesize
\renewcommand{\arraystretch}{0.88}
\setlength{\tabcolsep}{0pt}
\begin{tabular*}{\textwidth}{@{\extracolsep{\fill}}llrrrrr@{}}
\toprule
Editing model & Update instruction & Clean & Old kept & All sib.\ kept & Tgt ans. & Sib.\ ans. \\
\midrule
Qwen 3.5 9B & Mem0 default & 108 (70\%) & 36 (23\%) & 144 (94\%) & 137 (89\%) & 94\% \\
 & Fact-level rule & 145 (94\%) & 9 (6\%) & 154 (100\%) & 148 (96\%) & 100\% \\
 & Whole-memory rule & 132 (86\%) & 21 (14\%) & 153 (99\%) & 144 (94\%) & 99\% \\
\midrule
GLM-5.3 Flash & Mem0 default & 149 (97\%) & 5 (3\%) & 154 (100\%) & 154 (100\%) & 100\% \\
 & Fact-level rule & 150 (97\%) & 4 (3\%) & 154 (100\%) & 154 (100\%) & 100\% \\
 & Whole-memory rule & 118 (77\%) & 7 (5\%) & 125 (81\%) & 154 (100\%) & 81\% \\
\midrule
Muse Spark 1.3 & Mem0 default & 133 (86\%) & 20 (13\%) & 154 (100\%) & 134 (87\%) & 100\% \\
 & Fact-level rule & 137 (89\%) & 17 (11\%) & 154 (100\%) & 137 (89\%) & 100\% \\
 & Whole-memory rule & 12 (8\%) & 31 (20\%) & 44 (29\%) & 123 (80\%) & 29\% \\
\midrule
Reference (no model) & Keep memory, add new fact & 0 (0\%) & 154 (100\%) & 154 (100\%) & 151 (98\%) & 99\% \\
 & Rewrite the changed fact & 154 (100\%) & 0 (0\%) & 154 (100\%) & 154 (100\%) & 100\% \\
 & Delete whole memory & 0 (0\%) & 0 (0\%) & 0 (0\%) & 152 (99\%) & 0\% \\
\bottomrule
\end{tabular*}
\caption{\textbf{Mem0 single-update editing-model study} ($n{=}\MgCases{}$,
evaluated with a fixed Qwen~3.5 9B reader; referenced in
Section~\ref{sec:managers}). On Muse Spark~1.3, all 17 \texttt{fact\_level}
misses stem from empty Open Food Facts extractions.}
\label{tab:managers-full}
\end{table*}

\begin{table*}[p]
\centering
\footnotesize
\renewcommand{\arraystretch}{0.88}
\setlength{\tabcolsep}{0pt}
\begin{tabular*}{\textwidth}{@{\extracolsep{\fill}}llrrrr@{}}
\toprule
Editing model & Instruction & Clean target & No-op \texttt{UPDATE} & \texttt{ADD} duplicate & Additive merge \\
\midrule
Qwen 3.5 9B & Mem0 default & 69/69 (100\%) & 7/52 (13\%) & 31/57 (54\%) & 1/2 (50\%) \\
 & Fact-level rule & 98/98 (100\%) & 2/35 (6\%) & 25/45 (56\%) & 1/2 (50\%) \\
\midrule
GLM-5.3 Flash & Mem0 default & 134/134 (100\%) & 6/11 (55\%) & 5/16 (31\%) & 19/19 (100\%) \\
 & Fact-level rule & 158/158 (100\%) & 1/1 (100\%) & 4/7 (57\%) & 11/14 (79\%) \\
\midrule
Muse Spark 1.3 & Mem0 default & 170/170 (100\%) & --- & 0/5 (0\%) & 5/5 (100\%) \\
 & Fact-level rule & 180/180 (100\%) & --- & --- & --- \\
\bottomrule
\end{tabular*}
\caption{\textbf{Mem0 dense multi-update stress test: target accuracy stratified
by step-level editing outcome.} Across 180 sequential updates per arm, every
cleanly edited target is answered correctly (809 of 809), whereas local
Qwen~3.5~9B fails mainly via no-op \texttt{UPDATE}s and duplicate \texttt{ADD}s
and frontier models fail mainly via additive merges (referenced in
Section~\ref{sec:managers}).}
\label{tab:mem0-stress-mech}
\end{table*}

\end{document}